\documentclass[10pt,twocolumn,letterpaper]{article}

\usepackage[pagenumbers]{cvpr}

\usepackage{cuted} 

\usepackage{currfile} 

\usepackage{caption}

\usepackage{dsfont} 
\usepackage{array}

\usepackage[T1]{fontenc} 
\usepackage{tikz}
\usetikzlibrary{positioning,arrows.meta,fit,backgrounds,calc}
\usepackage{xspace}
\usepackage{placeins} 
\newcommand{\EM}{EM\xspace}
\newcommand{\dmm}{\,mm\xspace}

\definecolor{cvprblue}{rgb}{0.21,0.49,0.74}
\usepackage[pagebackref,breaklinks,colorlinks,allcolors=cvprblue]{hyperref}

\def\confName{CVPR}
\def\confYear{2027}

\title{SlipWM: A Transmission-Aware World Model\\for Robotic Colonoscopy}

\author{
Tuan-Anh Le$^{1}$\quad
Anh Mai Vu$^{1}$\quad
Son Thai Ly$^{1}$\quad
Vishal M. Patel$^{2}$\quad
Farshid Alambeigi$^{3}$\quad
Hien Van Nguyen$^{1}$\\[2mm]
$^{1}$University of Houston\quad
$^{2}$Johns Hopkins University\quad
$^{3}$Rice University\\[1mm]
{\small\tt tle99@cougarnet.uh.edu, mvu9@cougarnet.uh.edu, stly@cougarnet.uh.edu,}\\
{\small\tt vpatel36@jhu.edu, alambeigi@rice.edu, hvnguy35@central.uh.edu}
}

\begin{document}
\maketitle
\begin{strip}
\centering
\includegraphics[width=\linewidth]{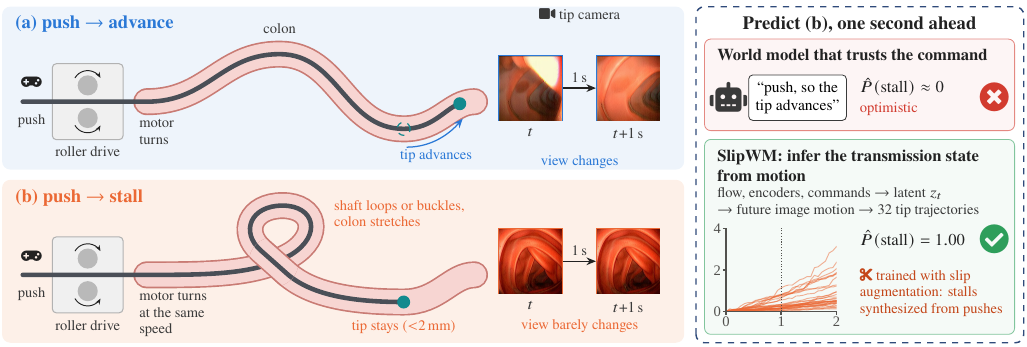}
\captionsetup{hypcap=false}
\captionof{figure}{\textbf{The tip does not always follow the push.}
(a) When a push transmits, the tip of the robotic colonoscope advances and its camera view changes.
(b) The same push, with the motor turning at the same speed, can be absorbed by the shaft, for instance by roller slip or by a loop that stretches the colon, so that the tip stays and the view barely changes.
This happens in 21\% of the seconds in which the robot pushes at full command.
A world model that trusts the command predicts progress; SlipWM infers the hidden transmission state from recent motion and predicts the stall.
Colon, shaft and the command-trusting model are schematic; the frames, one second apart, and the 32 sampled futures of SlipWM are real (\cref{sec:suppl-teaser}).}
\captionsetup{hypcap=true}
\label{fig:teaser}
\end{strip}

\begin{abstract}
A world model can follow a command faithfully and still be wrong about a flexible robot: between the motor that pushes the insertion tube of an endoscope and the camera at its tip lies a hidden transmission state, such as roller slip, shaft buckling or tip contact, that decides whether a push moves the tip at all.
We study this problem on a public robotic colonoscopy dataset that records commands, motor encoders, endoscopic video and an electromagnetically (\EM) tracked tip, and use the tracker as physical ground truth for what each command did.
In 21\% of the seconds in which the robot pushes at full command, the tip moves less than 2\dmm while the motor turns at its usual speed.
We propose SlipWM, a world model that infers the hidden state from a few seconds of optical flow, encoders and commands, and samples the future in two stages with diffusion: first the image motion the camera will see, then the tip trajectory given it.
Because its first stage needs no tracker, it adapts to a new acquisition set from episodes without \EM; when stalls are rare in training and no such episodes exist, \emph{slip augmentation}, counterfactual stalls made from recorded pushes by shrinking the future tip and image motion while the motor keeps turning, supplies the missing regime.
Used as a virtual sensor that needs no tip tracker at deployment, it predicts stalls one second ahead on held-out episodes with an AUC of 0.93 (0.88 for new stalls), ahead of a classifier with the same encoder and of optical-flow and privileged \EM baselines.
Models trained on acquisition sets in which stalls are rare predict tip advance for most stalls in other sets; a fine-tuned 4B-parameter video world model does so for 76\% of them with the \EM history as input and 86\% without it.
With episodes of the new sets without \EM, SlipWM predicts advance for 29\% of the stalls, against 43\% for the video model given the same episodes and seconds, and raises the stall AUC on held-out episodes of these sets from 0.82 to 0.92.
\end{abstract}

\section{Introduction}
\label{sec:intro}

World models that predict the consequences of actions are becoming a standard tool for simulation, planning and policy evaluation~\cite{ha2018worldmodels,hafner2023dreamerv3,yang2024unisim,bruce2024genie,bar2025nwm,nvidia2025cosmos,li2025worldeval}, and surgical robotics is adopting them quickly~\cite{he2025cosmoshsurgical,gamazo2026dreams,rapuri2026saw,bao2026surgicalwam,lin2026endowam}.
Recent benchmarks ask whether a world model \emph{follows} the action~\cite{yang2026mirabench,chen2026followactions}, a fair question when the command largely determines how the agent itself moves.

For a flexible endoscope, following the command can be the wrong prediction.
A robotic colonoscope advances when a roller pushes the insertion tube, and the force reaches the camera at the tip only through a long, compliant shaft.
Depending on how well the roller grips, whether the shaft bows or loops, and whether the tip presses against the wall, the same push can move the tip by a centimeter or not at all.
Endoscopists know the symptom as a loss of one-to-one transmission.
Loops of the insertion tube form in most procedures~\cite{bruce2018bending} and are difficult to recognize from the endoscopic view alone, which has motivated dedicated hardware such as magnetic endoscope imaging~\cite{shah2000magnetic} and embedded bending sensors~\cite{bruce2018bending}.
For a world model the consequence is precise: the command does not determine the motion of the tip; a hidden transmission state does.
A model that ignores this state should predict progress whenever the operator pushes. It should be \emph{optimistic}.

We study this problem on OpenRC~\cite{kapuria2026openrc}, a public robotic colonoscopy dataset that synchronizes operator commands, motor encoders, endoscopic video and an electromagnetic (\EM) tracker at the scope tip.
The tracker tells us what each command did, so predictions can be scored physically and without human raters.
We use \EM only for training and evaluation, never as an input: clinical and most robotic endoscopes lack tip tracking, so such a model is a virtual sensor, a step toward robots that act before the tip stalls.

Our analysis yields four findings (\cref{fig:teaser}).
First, transmission loss is frequent and persistent: in 21\% of the seconds in which the robot pushes at full command, the tip moves less than 2\dmm, while the insertion motor turns at the same speed as when the tip advances; a stalled second is followed by another stall with probability 0.80.
Second, the hidden state can be inferred from motion: a small world model that summarizes a few seconds of optical flow, motor encoders and commands into a latent, and samples the future image motion and then the tip trajectory with diffusion, predicts the onset of a stall one second ahead with an AUC of 0.88 on held-out episodes.
Third, transmission loss has to be present in the training data: a 4B-parameter Cosmos3-Edge model~\cite{nvidia2026cosmos3} fine-tuned on acquisition sets with few stalls predicts tip advance in 76\% of the stall seconds of other sets, even though it receives the \EM tip history (86\% without it), against 22\% of the same seconds when fine-tuned on all sets.
Fourth, the missing regime can be supplied without labels, in two ways.
Because our model predicts what the camera will see before where the tip will go, it learns a new acquisition set from episodes without \EM, reaching an AUC of 0.92 (0.82 without them) and lowering the share of stalls predicted as advance from 86\% to 30\% (29\% \vs 43\% for the video model on the same seconds).
Without such episodes, \emph{slip augmentation} turns advancing pushes into counterfactual stalls by shrinking future tip and image motion while keeping the motor signals; it raises the stall AUC of our model without its observation stage on held-out episodes of the stall-rich sets from 0.76 to 0.85, and changes the ranking little once real stalls are among the labeled training data.

\noindent Our contributions are:
\begin{itemize}
\item We formalize transmission loss as a hidden state for action-conditioned world models of flexible robots and quantify it on real robot data with \EM ground truth.
\item We define an evaluation protocol (stall and onset AUC, optimism rate, a leakage control, cross-set and leave-one-set-out splits) and show that models trained where stalls are rare, including a fine-tuned video world model, become optimistic where stalls are common.
\item We propose SlipWM, a world model that acts as a virtual sensor of transmission loss: it needs no \EM at test time and factorizes the future into observable image motion and tip motion. On held-out episodes it outperforms a classifier with the same encoder and inputs, latent and regression world models with the same inputs, and single-frame, optical-flow and privileged \EM baselines, and its samples answer further stall questions without retraining.
\item We show that this factorization lets the model adapt to a new acquisition set from episodes without \EM (video, encoders and commands): under the coverage gap it removes most of the optimism and ranks stalls better than auxiliary-loss, adversarial, pseudo-label and flow-forecast adaptation on the same video. Without such episodes, slip augmentation, a counterfactual augmentation of transmission loss that needs neither labels nor a simulator, recovers part of the lost ranking.
\end{itemize}

\section{Related Work}
\label{sec:related}

\paragraph{Action-conditioned world models.}
World models predict future observations or states given actions, either in a learned latent space~\cite{ha2018worldmodels,hafner2023dreamerv3,assran2025vjepa2} or in pixels~\cite{finn2016unsupervised,yang2024unisim,bruce2024genie,hu2023gaia1,alonso2024diamond,bar2025nwm}, and large video foundation models are now fine-tuned for robots~\cite{nvidia2025cosmos,nvidia2026cosmos3}.
MiraBench~\cite{yang2026mirabench} measures action reliability and an optimism bias with human raters, and Chen \etal~\cite{chen2026followactions} diagnose action following against ground truth that exists only in simulation.
We work on a real robot whose tip is tracked, so the effect of every command is measured.
The question also changes: a correct model of a flexible robot must sometimes \emph{not} follow the command.

\paragraph{World models and video generation in surgery and endoscopy.}
Surgical world models condition video generation on robot kinematics or actions~\cite{he2025cosmoshsurgical,gamazo2026dreams,rapuri2026saw,li2026kvlr,bao2026surgicalwam}; see~\cite{huang2026survey} for a survey.
Most target rigid laparoscopic instruments, where the command moves the tool almost directly.
EndoWAM~\cite{lin2026endowam} learns a world-action model for flexible endoscopic navigation in ureteroscopy, esophagoscopy and ERCP, but does not model loss of transmission.
Endoscopic video generators~\cite{fu2026colodiff,fu2026depthpilot,liu2026crossscope} are not conditioned on robot commands.
Colonoscopy datasets with geometric ground truth~\cite{bobrow2022c3vd,golhar2025c3vdv2,luk2026defcol} provide depth and camera pose but no commands.
We use OpenRC~\cite{kapuria2026openrc}, part of the Open-H-Embodiment collection~\cite{openh2026} and, to our knowledge, the only colonoscopy dataset that records commands, motor encoders, video and tip pose together.

\paragraph{Continuum robots and looping.}
Tendon-driven and flexible robots exhibit friction, hysteresis and configuration-dependent behavior~\cite{burgnerkahrs2015continuum,do2014hysteresis}.
Yang \etal~\cite{yang2026tdcrflow} model these dynamics probabilistically with history-conditioned flow matching on kinematic signals.
In colonoscopy, insertion, withdrawal and stop have been classified from optical flow in recorded video~\cite{cho2019cecum}.
A robotic-endoscope patent detects buckling as it occurs by comparing measured and commanded status, with the optical flow of the tip camera among its sensing options~\cite{noonan2019buckling}.
Rovers detect wheel slip by comparing visual and wheel odometry~\cite{maimone2007vo} and predict it from terrain appearance~\cite{angelova2007slip}.
We predict the stall a second ahead from signals that a robotic endoscope already has (video, encoders and commands) and evaluate the prediction inside an action-conditioned world model.

\paragraph{Counterfactual and randomized dynamics.}
Robot learning randomizes simulated dynamics so that policies cope with dynamics they have not seen~\cite{tobin2017domain,peng2018dynamics}, and counterfactual data augmentation recombines recorded transitions into new valid ones~\cite{pitis2020coda,pitis2022mocoda}; video models learn from changes of playback speed~\cite{benaim2020speednet}.
Slip augmentation does this without a simulator, using the fact that the motor signals do not change when the tip stalls.

\paragraph{Adaptation with unlabeled data.}
Domain-adversarial training~\cite{ganin2016dann} and reconstruction or self-supervised target tasks~\cite{ghifary2016drcn,sun2019udass} adapt features to unlabeled target data, and test-time methods adapt with self-supervised or entropy objectives~\cite{sun2020ttt,wang2021tent}, also for robot policies~\cite{hansen2021pad}; policies and world models have also been pre-trained on action-free video~\cite{seo2022apv,baker2022vpt,schmidt2024lapo}.
Closest to our factorization, policies use generated video or motion as a stage between observations and actions~\cite{du2023unipi,wen2024atm,xu2025im2flow2act,collins2025amplify}.
Here that stage adapts to a change in transmission: the model learns a new acquisition set from its video, without a tracker.

\paragraph{Inferring hidden dynamics from history.}
Stochastic latent dynamics models represent uncertain motion under partial observability~\cite{hafner2019planet,hafner2023dreamerv3}, and we compare with one; adaptation modules and context-conditioned models infer dynamics from recent history~\cite{yu2017preparing,kumar2021rma,nagabandi2019adapt,lee2020cadm,lee2020quadruped}.
Our trajectory head follows diffusion models for actions and trajectories~\cite{ho2020ddpm,karras2022edm,chi2023diffusionpolicy,gu2022mid,jiang2023motiondiffuser}, which sample multimodal futures.

\section{Transmission Loss in Robotic Colonoscopy}
\label{sec:problem}

\paragraph{Data.}
OpenRC~\cite{kapuria2026openrc} contains 1{,}894 teleoperated episodes (about 19.4\,h at 30\,Hz) recorded with a robotized colonoscope in two colon phantoms, one acquisition set for the first phantom and four for the second.
Each frame provides the endoscopic image ($383{\times}396$), the operator command $u_t=(\text{bend}_x,\text{bend}_y,\text{insertion},\text{home})$, three motor encoder readings $e_t$, and the tip pose $(p_t,R_t)$ from an \EM tracker in tracker coordinates.
The tracker reports poses in its own frame and is not calibrated to the camera~\cite{kapuria2026openrc}, so we only use tip motion relative to the current pose within an episode.

\paragraph{Labels.}
We evaluate on a grid of one-second windows.
A window starting at frame $t$ is \emph{eligible} if it belongs to an insertion task and the robot pushes at full command without bending for the whole second, \ie $u_{t:t+29}$ has insertion $=1$ and all other channels $=0$.
An eligible window is a \emph{stall} if the net tip displacement is below $\delta=2$\dmm:
\begin{equation}
s_t=\mathds{1}\big[\lVert p_{t+30}-p_t\rVert<\delta\big].
\label{eq:stall}
\end{equation}
An eligible window is an \emph{onset} window if the tip moved at least $\delta$ during the preceding second.
A stall in an onset window is a new stall rather than the continuation of an old one, and predicting it is the harder and more useful problem.

\paragraph{How often, and how persistent?}
On the training split (\cref{sec:protocol}), 20.8\% of 8{,}346 eligible seconds are stalls.
The insertion motor turns at the same rate in stalled and advancing seconds (median 651 \vs 652 counts/s), so the encoders alone cannot reveal a stall.
Stalls persist: a stalled second is followed by another stall with probability 0.80, and an advancing second by a stall with probability 0.08.
The rate varies strongly between acquisition sets: 95\% of the stalls fall in Phantom~2 sets~3--4 (30--33\% of their seconds, 0.9--5.2\% in the other sets), where transmission is reduced throughout the session (\cref{sec:suppl-ratio}), but it also varies within episodes (\cref{fig:episode} in the supplement).
The labels are not an artifact of the tracker: the median optical-flow magnitude of the same second, computed from the video alone, has a Spearman correlation of 0.82 with the \EM displacement and is 0.44\,px per frame pair in stalls against 1.56\,px when advancing.
The data do not tell us \emph{why} the tip stalls: roller slip, shaft buckling and tip--wall contact look alike to encoders and tracker.
We therefore speak of transmission loss rather than looping.

\section{A World Model with a Transmission State}
\label{sec:method}

\begin{figure*}[t]
\centering
\includegraphics[width=\linewidth]{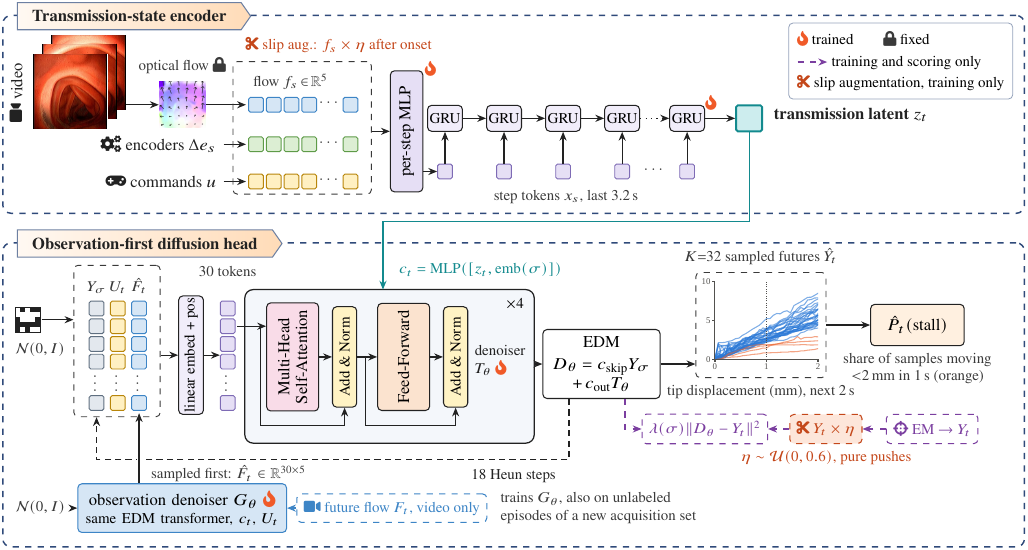}
\caption{\textbf{Overview of SlipWM.}
Top: per 15\,Hz step, optical-flow statistics, encoder changes and commands are embedded and read by a GRU over the last 3.2\,s; its final state is the transmission latent $z_t$.
Bottom: the observation denoiser $G_\theta$ first samples the optical flow of the next 2\,s, $\hat F_t$, which needs only video to train and therefore also learns from unlabeled episodes of a new acquisition set.
Each of the 30 future steps is a token of the noisy tip motion $Y_\sigma$, the commands to be tested $U_t$ and the sampled flow; conditioned on $z_t$ through a token $c_t$, an EDM~\cite{karras2022edm} transformer denoises them in 18 Heun steps into $K{=}32$ tip trajectories, which give the stall probability.
\EM supervises training and scores predictions but is never an input; during training, slip augmentation scales the flow and the targets of some pure pushes by $\eta$ (orange).
Frames, flow and samples are real, from the advancing second (A) of \cref{fig:episode}; the flow image spans 1/3\,s.}
\label{fig:arch}
\end{figure*}

\paragraph{Task.}
At frame $t$ the model observes a history $\mathcal{H}_t$ of video, encoders and past commands, and receives the commands $U_t=u_{t:t+59}$ planned for the next two seconds.
It predicts the distribution of the future tip motion $Y_t=(y_{t,1},\dots,y_{t,30})$ at 15\,Hz over 2\,s, where
\begin{equation}
y_{t,j}=\big[R_t^\top(p_{t+2j}-p_t),\ \log(R_t^\top R_{t+2j})^\vee\big]
\label{eq:target}
\end{equation}
is the translation and rotation vector of the tip in its current frame.
\EM provides $Y_t$ for training and scoring only; it is never part of $\mathcal{H}_t$.
The predicted stall probability is the share of $K$ sampled trajectories whose displacement after one second stays below $\delta$:
\begin{equation}
\hat P_t(\text{stall})=\frac1K\sum_{k=1}^K\mathds{1}\big[\lVert \hat y^{(k)}_{t,15,1:3}\rVert<\delta\big].
\label{eq:pstall}
\end{equation}
The same samples answer other questions, and the threshold can be changed without retraining.

\paragraph{History encoder and transmission latent.}
We summarize the history at the 15\,Hz rate of the video.
For each step, ending at frame $s$, the input $x_s$ concatenates five optical-flow statistics $f_s$ between frames $s-2$ and $s$ (median and mean magnitude, mean horizontal and vertical flow, and mean radial component; \cref{sec:suppl-impl}), the encoder change $\Delta e_s=e_s-e_{s-2}$, the two commands issued during the step, and a validity flag for padded steps.
A per-step MLP followed by a two-layer GRU~\cite{cho2014gru} reads the last $L$ steps and returns its final hidden state as the transmission latent $z_t\in\mathbb{R}^{256}$.
The latent is inferred in context from the episode's own history, with no test-time optimization, much like the adaptation module of RMA~\cite{kumar2021rma}.
We use $L=48$ (3.2\,s).
As an ablation, appearance features $a_s$ (CLS and mean patch token of a frozen DINOv2-S~\cite{oquab2024dinov2}) can be added to $x_s$.

\paragraph{Observation-first diffusion head.}
The future is multimodal: in the next second the tip may advance or stall.
A regression head would average the two into a slow advance that rarely happens, so we sample with EDM~\cite{karras2022edm}.
Rather than mapping $z_t$ to tip motion directly, we first predict what the camera will see.
Let $F_t=(f_{t+2},f_{t+4},\dots,f_{t+60})$ be the flow statistics of the next two seconds, which are observable from video alone.
We factorize
\begin{equation}
p_\theta(Y_t,F_t\mid z_t,U_t)=p_\theta(F_t\mid z_t,U_t)\;p_\theta(Y_t\mid z_t,U_t,F_t),
\label{eq:factor}
\end{equation}
and model both factors with the same denoiser architecture: a four-layer transformer over 30 tokens, one per future step, conditioned on $z_t$ and the noise level through a prepended token $c_t$.
For the observation denoiser $G_\theta$, token $j$ embeds the noisy flow $f_{t+2j}$ and the two commands of that step; for the tip denoiser $T_\theta$, it embeds the noisy target $y_{t,j}$, the two commands and the flow $f_{t+2j}$.
With EDM preconditioning, $D_\theta(Y;\sigma)=c_\text{skip}(\sigma)Y+c_\text{out}(\sigma)T_\theta(c_\text{in}(\sigma)Y;c_\text{noise}(\sigma),z_t,U_t,F_t)$, and analogously for $G_\theta$, we minimize
\begin{equation}
\mathcal{L}_\text{tip}=\mathbb{E}_{\sigma,n}\Big[\lambda(\sigma)\,\big\lVert D_\theta(Y_t+\sigma n;\sigma)-Y_t\big\rVert^2\Big],
\label{eq:loss}
\end{equation}
and the corresponding loss $\mathcal{L}_\text{obs}$ on $F_t$, with $\ln\sigma\sim\mathcal{N}(-1.2,1.2^2)$, $n\sim\mathcal{N}(0,I)$, $\sigma_\text{data}=1$ on normalized targets, and the EDM weighting $\lambda(\sigma)$.
During training the tip denoiser receives the recorded $F_t$.
At test time we draw $K=32$ flow futures $\hat F^{(k)}_t$ with the deterministic 18-step Heun sampler and then one tip trajectory $\hat Y^{(k)}_t$ for each.
Given the recorded future flow instead of sampled flow (an oracle, since it uses future video), SlipWM reaches a validation stall AUC of 0.987 instead of 0.922: the tip denoiser has learned the image-to-tip relation, and the remaining error lies in predicting the image motion.

\paragraph{Slip augmentation.}
A model seldom infers a transmission state that is rare in its training data (\cref{sec:g2}), so our final model is trained with synthesized transmission loss.
For a training window whose next second is a pure push, we ask what the sensors would have recorded had the same push transmitted only a fraction $\eta$ of its motion, starting $\tau$ steps ago:
\begin{equation}
\begin{gathered}
Y'_t=\eta\,Y_t,\qquad F'_t=\eta\,F_t,\\
f'_s=\begin{cases}\eta\,f_s & \text{if } t-s<2\tau \text{ and } u_s \text{ is a pure push},\\ f_s & \text{otherwise},\end{cases}
\end{gathered}
\label{eq:slip}
\end{equation}
with $\eta\sim\mathcal{U}(0,0.6)$ and $\tau\sim\mathcal{U}\{0,\dots,45\}$ (up to 3\,s), applied to half of these windows in each batch.
Encoders and commands stay unchanged, as the motor keeps turning in a stall.
\Cref{eq:slip} reproduces a uniform slowdown along the same path exactly for constant-velocity motion and to first order otherwise, and the flow statistics scale linearly with the flow field.
No label or simulator is needed.

\paragraph{Adapting to a new acquisition set with video.}
Of the two factors, only $p(Y_t\mid z_t,U_t,F_t)$ needs the tracker.
When episodes of a new acquisition set are available without \EM (or any label), we add them to training through $\mathcal{L}_\text{obs}$ only, with slip augmentation:
\begin{equation}
\mathcal{L}=\mathcal{L}_\text{tip}+\mathcal{L}_\text{obs}+\mathcal{L}_\text{obs}^\text{new}.
\label{eq:total}
\end{equation}
Its gradient reaches the history encoder as well, so $z_t$ and the predicted image motion adapt to the new set, while the tip denoiser keeps the image-to-tip relation learned on the tracked episodes.
This is unsupervised domain adaptation with unlabeled video, not test-time optimization: the new episodes are disjoint from the episodes we score.

\paragraph{Training.}
The encoder and both denoisers are trained jointly from scratch on all training windows, not only on eligible ones, for 40k steps with batch size 512, AdamW (learning rate $3\cdot10^{-4}$, weight decay 0.01, cosine schedule) and an exponential moving average of the weights.
The model has 8.0M parameters and trains in about 35 minutes on one NVIDIA L40S (55 when adapting).

\section{Experiments}
\label{sec:experiments}

\begin{table*}[t]
\centering
\caption{\textbf{Test results} (279 held-out episodes, 1{,}765 eligible seconds). Learned models: mean${\pm}$std over three seeds (AP$_\text{onset}$, FPR@R80: means). Bold: best per column. $^\ast$One trajectory, ranked by its predicted displacement (no Brier score). $^\ddagger$Gives 25--34\% of new stalls probability 0, so FPR@R80 is 1.}
\label{tab:main}
\small
\renewcommand{\arraystretch}{0.92}
\begin{tabular}{@{}lcccccc@{}}
\toprule
Model & Stall AUC$\uparrow$ & Onset AUC$\uparrow$ & AP$_\text{onset}\uparrow$ & Optimism$\downarrow$ & Brier$\downarrow$ & FPR@R80$\downarrow$\\
\midrule
\multicolumn{7}{@{}l}{\textit{Non-learned and privileged references}}\\
Flow logistic & 0.873 & 0.786 & 0.192 & 0.43 & 0.104 & 0.38 \\
EM persistence & 0.893 & 0.797 & 0.229 & -- & -- & 0.35 \\
\midrule
\multicolumn{7}{@{}l}{\textit{Same encoder and inputs, stall predicted directly or from the forecast flow}}\\
Classifier & 0.880{\scriptsize$\pm$0.006} & 0.819{\scriptsize$\pm$0.010} & 0.326 & 0.39{\scriptsize$\pm$0.01} & 0.122{\scriptsize$\pm$0.005} & 0.34 \\
Classifier + slip aug. & 0.864{\scriptsize$\pm$0.004} & 0.791{\scriptsize$\pm$0.006} & 0.358 & 0.37{\scriptsize$\pm$0.01} & 0.107{\scriptsize$\pm$0.006} & 0.36 \\
Flow forecast + flow logistic & 0.916{\scriptsize$\pm$0.002} & 0.856{\scriptsize$\pm$0.002} & 0.357 & 0.33{\scriptsize$\pm$0.00} & -- & 0.25 \\
\midrule
\multicolumn{7}{@{}l}{\textit{World models (32 sampled trajectories per second)}}\\
Single frame (DINOv2) & 0.806{\scriptsize$\pm$0.002} & 0.776{\scriptsize$\pm$0.014} & 0.226 & 0.80{\scriptsize$\pm$0.01} & 0.133{\scriptsize$\pm$0.002} & 0.49 \\
Latent world model (RSSM)$^\ddagger$ & 0.889{\scriptsize$\pm$0.005} & 0.787{\scriptsize$\pm$0.019} & 0.325 & 0.48{\scriptsize$\pm$0.03} & 0.091{\scriptsize$\pm$0.002} & 1.00 \\
Regression (one trajectory)$^\ast$ & 0.911{\scriptsize$\pm$0.006} & 0.851{\scriptsize$\pm$0.006} & 0.376 & 0.37{\scriptsize$\pm$0.01} & -- & 0.25 \\
SlipWM w/o observation stage & 0.931{\scriptsize$\pm$0.001} & 0.876{\scriptsize$\pm$0.004} & 0.428 & 0.28{\scriptsize$\pm$0.01} & 0.076{\scriptsize$\pm$0.001} & 0.26 \\
SlipWM w/o slip augmentation & \textbf{0.933}{\scriptsize$\pm$0.001} & 0.881{\scriptsize$\pm$0.005} & \textbf{0.453} & \textbf{0.27}{\scriptsize$\pm$0.01} & \textbf{0.072}{\scriptsize$\pm$0.000} & 0.19 \\
\textbf{SlipWM (ours)} & \textbf{0.933}{\scriptsize$\pm$0.002} & \textbf{0.882}{\scriptsize$\pm$0.007} & 0.445 & \textbf{0.27}{\scriptsize$\pm$0.01} & 0.074{\scriptsize$\pm$0.000} & \textbf{0.17} \\
\bottomrule
\end{tabular}

\end{table*}

\begin{table*}[t]
\centering
\caption{\textbf{Ablations on validation} (mean${\pm}$std over $n$ seeds). App.: DINOv2 appearance features; Flow: optical-flow statistics ($^\ast$plus a 4$\times$4 grid of flow cells); Enc.: motor encoders; Cmd.: past commands; obs.\ stage: observation-first head (\cref{sec:method}). All models also receive the future commands. ES: energy score of tip positions over 2\,s. Bold: best per column.}
\label{tab:ablation}
\small
\renewcommand{\arraystretch}{0.92}
\begin{tabular}{@{}llccccccccc@{}}
\toprule
Input & History & App. & Flow & Enc. & Cmd. & Stall AUC$\uparrow$ & Onset AUC$\uparrow$ & Optim.$\downarrow$ & ES (mm)$\downarrow$ & $n$\\
\midrule
Acquisition-set identity & -- &  &  &  &  & 0.709 & 0.680 & 0.74 & 18.6 & 1 \\
\midrule
Commands & 10 s &  &  &  & \checkmark & 0.730 & 0.670 & 0.50 & 19.3 & 1 \\
Encoders + commands & 10 s &  &  & \checkmark & \checkmark & 0.726 & 0.679 & 0.57 & 18.6 & 1 \\
\midrule
Single frame & frame & \checkmark &  &  &  & 0.796{\scriptsize$\pm$0.007} & 0.725{\scriptsize$\pm$0.008} & 0.62 & 15.5 & 3 \\
Appearance history & 10 s & \checkmark &  & \checkmark & \checkmark & 0.796{\scriptsize$\pm$0.011} & 0.742{\scriptsize$\pm$0.010} & 0.50{\scriptsize$\pm$0.02} & 14.7 & 3 \\
\midrule
Appearance + motion & 1 s & \checkmark & \checkmark & \checkmark & \checkmark & 0.894{\scriptsize$\pm$0.002} & 0.825{\scriptsize$\pm$0.003} & 0.41{\scriptsize$\pm$0.01} & \textbf{13.5} & 3 \\
Appearance + motion & 10 s & \checkmark & \checkmark & \checkmark & \checkmark & 0.875{\scriptsize$\pm$0.007} & 0.816{\scriptsize$\pm$0.020} & 0.38{\scriptsize$\pm$0.02} & 13.7 & 3 \\
\midrule
Motion & 1 s &  & \checkmark & \checkmark & \checkmark & 0.919{\scriptsize$\pm$0.001} & 0.852{\scriptsize$\pm$0.002} & 0.25 & 14.7 & 3 \\
Motion (selected input) & 3.2 s &  & \checkmark & \checkmark & \checkmark & 0.919{\scriptsize$\pm$0.001} & 0.855{\scriptsize$\pm$0.005} & 0.24{\scriptsize$\pm$0.01} & 14.1 & 3 \\
Motion + slip aug. & 3.2 s &  & \checkmark & \checkmark & \checkmark & \textbf{0.923}{\scriptsize$\pm$0.002} & 0.859{\scriptsize$\pm$0.003} & \textbf{0.22}{\scriptsize$\pm$0.01} & 14.1 & 3 \\
Motion + obs.\ stage & 3.2 s &  & \checkmark & \checkmark & \checkmark & 0.920{\scriptsize$\pm$0.002} & 0.852{\scriptsize$\pm$0.005} & \textbf{0.22} & 13.7 & 3 \\
\textbf{SlipWM (both)} & 3.2 s &  & \checkmark & \checkmark & \checkmark & 0.922{\scriptsize$\pm$0.001} & \textbf{0.862}{\scriptsize$\pm$0.005} & 0.23{\scriptsize$\pm$0.01} & 13.8 & 3 \\
Motion & 10 s &  & \checkmark & \checkmark & \checkmark & 0.912{\scriptsize$\pm$0.003} & 0.848{\scriptsize$\pm$0.005} & 0.25{\scriptsize$\pm$0.01} & 14.0 & 3 \\
Motion & 30 s &  & \checkmark & \checkmark & \checkmark & 0.906{\scriptsize$\pm$0.002} & 0.843{\scriptsize$\pm$0.004} & 0.27{\scriptsize$\pm$0.01} & 14.2 & 3 \\
Motion, 4$\times$4 flow grid & 10 s &  & \checkmark$^\ast$ & \checkmark & \checkmark & 0.916{\scriptsize$\pm$0.001} & 0.856{\scriptsize$\pm$0.001} & 0.26 & 13.6 & 3 \\
\midrule
Flow logistic (no world model) & 1 s & & \checkmark & & & 0.878 & 0.781 & -- & -- & -- \\
\bottomrule
\end{tabular}

\end{table*}

\subsection{Protocol}
\label{sec:protocol}

\paragraph{Splits.}
We split episodes, not windows, 70/15/15 within each acquisition set, so that every split contains the stall-rich sets; 45 episodes shorter than about three seconds are excluded.
This yields 1{,}294 training, 276 validation and 279 test episodes.
The test split contains 1{,}765 eligible seconds (19.0\% stalls), 1{,}424 of them onset windows (7.7\%).

\paragraph{Model selection.}
We select the inputs on validation: among the input configurations of \cref{tab:ablation}, the highest mean onset AUC, with near-ties ($\le0.005$) broken by the lower optimism rate.
This selects 3.2\,s of optical flow, encoders and commands, which SlipWM combines with the observation-first head and slip augmentation.

\paragraph{Metrics.}
All metrics are computed on eligible one-second windows.
\emph{Stall AUC} ranks $\hat P_t(\text{stall})$ against the label of \cref{eq:stall}; \emph{onset AUC} does the same on onset windows only, where the tip still advanced during the previous second.
We also report the average precision on onset windows (AP$_\text{onset}$) and the false-alarm rate on advancing onset windows at 80\% recall of new stalls (FPR@R80).
The \emph{optimism rate} is the miss rate at threshold 0.5, the share of true stalls predicted as advance ($\hat P_t<0.5$).
Calibration is measured by the Brier score~\cite{brier1950verification}, and the full trajectory by the energy score (ES)~\cite{gneiting2007scoring} of the sampled tip positions over 2\,s.

\paragraph{Baselines.}
\emph{Flow logistic} is a logistic regression on the optical-flow statistics of the previous second, fit on training windows.
\emph{\EM persistence} scores a window by the negative tip displacement of the previous second; it uses the tracker, so it is only a privileged reference.
\emph{Single frame} is our model with DINOv2 features of the current frame as its only history.
Two world models get the inputs and target of SlipWM: a \emph{latent world model}, a DreamerV3-style~\cite{hafner2023dreamerv3} state-space model that imagines the next 2\,s from its prior, and a \emph{regression} of one trajectory.
The \emph{classifier} shares the encoder and inputs of SlipWM but replaces the diffusion head by an MLP on $z_t$ and the commands of the next second that predicts the stall directly (binary cross-entropy on all training windows), with and without slip augmentation; the \emph{flow forecast} instead regresses the next second's flow and scores it with a logistic regression (\cref{sec:suppl-impl}).
Finally, the \emph{Cosmos3-Edge fine-tune} is a 4B-parameter video world model~\cite{nvidia2026cosmos3} conditioned on 3.2\,s of video, encoders and commands, and on the \EM tip pose where stated (\cref{sec:suppl-impl}).

\subsection{Main results}
\label{sec:main}

\Cref{tab:main} reports the test results.
SlipWM reaches a stall AUC of 0.933 and an onset AUC of 0.882, ahead of the classifier with the same encoder and inputs (0.880 and 0.819), the latent world model (0.889 and 0.787), the regression (0.911 and 0.851), the flow forecast (0.916 and 0.856), the single-frame model (0.806 and 0.776), the flow logistic baseline (0.873 and 0.786), and \EM persistence (0.893 and 0.797), which has access to the tracker.
An episode-level bootstrap confirms every stall-AUC gap to these baselines but not the onset gaps to the classifier, regression and flow forecast (\cref{tab:bootstrap}); with five-fold cross-validation over all episodes (2{,}713 stalls), these are significant too ($+$0.031 to $+$0.081, \cref{tab:kfold}).
Within each acquisition set, SlipWM stays ahead of every \EM-free baseline in stall and onset AUC (\cref{tab:withinset}).
Imagining the future without an observable stage, the latent world model predicts advance for 48\% of the stalls; the regression averages stall and advance into one trajectory (energy score 24.0 \vs 15.4\,mm).
On onset windows our average precision is 0.45, 5.8 times the base rate of 7.7\%, and the model is better calibrated than the flow logistic baseline and the classifier (Brier 0.074 \vs 0.104 and 0.122).
Within the acquisition sets seen in training, the observation stage changes the ranking little (0.931 and 0.876 without it) but makes the model more selective: at 80\% recall of new stalls it raises a false alarm in 17\% of advancing onset seconds, against 26\% without it (\cref{fig:operating} in the supplement).
Slip augmentation changes the ranking significantly only without target video or on held-out sets (\cref{sec:shift}), not on the test split (0.933 and 0.881 without it) or adapted group~C.

\paragraph{Why sample trajectories?}
Slip augmentation lowers the stall AUC of the classifier on the test split (0.880 to 0.864) and on every held-out set of \cref{tab:loso} in the supplement, but raises that of SlipWM on every held-out set: a binary label can only flip, while shrunken trajectories teach a graded relation between image and tip motion.
The samples also answer questions the classifier was not trained for (\cref{tab:queries}): a stall at 1, 3 or 5\,mm (AUC 0.92--0.94 \vs 0.84--0.89 for the augmented classifier) or between 1 and 2\,s ahead (0.891 \vs 0.813), and a stall defined by the transmission ratio, tip displacement over that expected from the encoder (0.946 \vs 0.885 at ratio 0.35, \cref{sec:suppl-ratio}); during steady advance, it raises a false alarm in 0.3\% of the seconds (\cref{sec:suppl-normal}).

\subsection{Optimism under acquisition-set shift}
\label{sec:g2}

On 300 validation seconds of Phantom~2 sets~3--4, half of them stalls, the fine-tuned Cosmos3-Edge model (one rollout per second, \cref{sec:suppl-impl}) predicts advance in 69\% of the stalls, with a mean predicted displacement of 3.3\,mm where the tip moved 1.0\,mm, even though it receives the \EM history of the tip (\cref{tab:g2,fig:g2,fig:cosmos} in the supplement).

The model was trained on the three acquisition sets in which stalls are rare (Phantom~1 set~1 and Phantom~2 sets~1--2; 1.4--6.5\% of their eligible seconds), while the evaluation sets stall about 30\% of the time.
Retrained on these episodes, our model without the observation stage and slip augmentation is more optimistic (96\%); trained on all sets, it predicts advance for 19\% of stalls in the test seconds of these sets scored for the video model, which does so for 22\% (76\% trained on the three sets).
Optimism is largely a matter of coverage: neither model infers a rare state.

\subsection{Coverage gap}
\label{sec:shift}

\begin{table*}[t]
\centering
\caption{\textbf{Coverage gap.} Trained on the three acquisition sets in which stalls are rare (Phantom~1 set~1, Phantom~2 sets~1--2); Models in the second block also use the unlabeled video of 571 training episodes of Phantom~2 sets~3--4 (group A). Scored on groups B (122 validation episodes, 37\% stalls) and C (123 test episodes, 59 with eligible seconds; 31\%) of these sets, whose video no model saw. Mean over three seeds. False alarm ($\hat P\geq0.5$ on advancing seconds) trades off against optimism and is not ranked. $^\ast$As in \cref{tab:main}. Bold: best per column.}
\label{tab:shift}
\small
\renewcommand{\arraystretch}{0.92}
\begin{tabular}{@{}lcccccccccc@{}}
\toprule
 & \multicolumn{2}{c}{Stall AUC$\uparrow$} & \multicolumn{2}{c}{Onset AUC$\uparrow$} & \multicolumn{2}{c}{Optimism$\downarrow$} & \multicolumn{2}{c}{False alarm} & Brier$\downarrow$ & ES (mm)$\downarrow$\\
\cmidrule(lr){2-3}\cmidrule(lr){4-5}\cmidrule(lr){6-7}\cmidrule(lr){8-9}\cmidrule(l){10-11}
Model & B & C & B & C & B & C & B & C & C & C\\
\midrule
\multicolumn{11}{@{}l}{\textit{Source sets only}}\\
Flow logistic & 0.862 & 0.870 & 0.733 & 0.737 & 1.00 & 1.00 & 0.000 & 0.000 & 0.250 & -- \\
Classifier & 0.713 & 0.777 & 0.680 & 0.701 & 0.88 & 0.85 & 0.051 & 0.030 & 0.270 & -- \\
Classifier + slip aug. & 0.708 & 0.761 & 0.674 & 0.686 & 0.78 & 0.77 & 0.062 & 0.039 & 0.214 & -- \\
SlipWM w/o obs.\ stage and slip aug. & 0.684 & 0.761 & 0.668 & 0.695 & 0.96 & 0.96 & 0.012 & 0.011 & 0.228 & 17.8 \\
SlipWM w/o obs.\ stage & 0.767 & 0.845 & 0.758 & 0.778 & 0.87 & 0.78 & 0.030 & 0.021 & 0.169 & 16.5 \\
Latent world model (RSSM) & 0.627 & 0.641 & 0.588 & 0.585 & 1.00 & 0.99 & 0.001 & 0.002 & 0.288 & 22.6 \\
Regression (one trajectory)$^\ast$ & 0.592 & 0.723 & 0.608 & 0.678 & 0.95 & 0.93 & 0.031 & 0.018 & -- & 28.7 \\
Flow forecast + flow logistic & 0.756 & 0.818 & 0.709 & 0.744 & 0.80 & 0.71 & 0.064 & 0.038 & -- & -- \\
SlipWM w/o target video & 0.747 & 0.817 & 0.770 & 0.793 & 0.93 & 0.86 & 0.022 & 0.019 & 0.192 & 16.5 \\
\midrule
\multicolumn{11}{@{}l}{\textit{Source sets + unlabeled video of group A}}\\
Latent world model (RSSM) & 0.744 & 0.754 & 0.626 & 0.638 & 0.97 & 0.98 & 0.002 & 0.001 & 0.263 & 19.7 \\
SlipWM w/o obs.\ stage, + aux.\ flow loss & 0.865 & 0.894 & 0.806 & 0.830 & 0.68 & 0.67 & 0.026 & 0.023 & 0.143 & 14.8 \\
SlipWM w/o obs.\ stage, + DANN & 0.856 & 0.879 & 0.778 & 0.824 & 0.35 & 0.38 & 0.159 & 0.117 & 0.133 & 16.1 \\
Classifier + flow pseudo-labels & 0.850 & 0.855 & 0.763 & 0.770 & 0.30 & 0.32 & 0.147 & 0.139 & 0.180 & -- \\
Flow forecast + flow logistic & 0.898 & 0.902 & 0.809 & 0.836 & \textbf{0.27} & \textbf{0.29} & 0.105 & 0.096 & -- & -- \\
SlipWM w/o slip aug. & 0.898 & 0.920 & 0.821 & 0.861 & 0.35 & 0.34 & 0.078 & 0.065 & 0.106 & 13.8 \\
\textbf{SlipWM} & \textbf{0.906} & \textbf{0.924} & \textbf{0.838} & \textbf{0.871} & 0.30 & 0.30 & 0.092 & 0.076 & \textbf{0.101} & \textbf{13.7} \\
\bottomrule
\end{tabular}

\end{table*}

\paragraph{Setup.}
We train on the episodes of \cref{sec:g2} and evaluate on the validation and test episodes of Phantom~2 sets~3--4 (groups B and C, \cref{tab:shift}).
The 571 training episodes of these sets (group A) serve as unlabeled video: SlipWM uses their video, encoders and commands through $\mathcal{L}_\text{obs}^\text{new}$ (\cref{eq:total}), never their tracker.
Two adaptation baselines use the same video with SlipWM without the observation stage: an auxiliary denoiser of the future flow from $z_t$, and domain-adversarial alignment of $z_t$ (DANN~\cite{ganin2016dann}).

\paragraph{Results.}
Without the new video, every learned model predicts advance for at least 71\% of the stalls in group C, and the logistic baseline, whose prior comes from the source sets, never predicts one.
Re-weighting them to the stall prior of the new sets does not reach the operating point of the adapted SlipWM: the shift is not a pure prior shift (\cref{tab:labelshift}).
Slip augmentation raises the stall AUC on C from 0.761 to 0.845, whereas oversampling real stalls to 20\% does not (0.753; \cref{tab:bootstrap}); the observation stage alone does not help (0.817).
Adapted with unlabeled video, SlipWM ranks stalls with an AUC of 0.906 on B and 0.924 on C, against 0.767 and 0.845 without the observation stage and 0.862 and 0.870 for the flow logistic baseline, the best without target data.
30\% of group A (171 episodes) already gives the same optimism on C, 10\% halves it (\cref{tab:unlfrac}).
The baselines adapted on the same video help less: the auxiliary flow loss raises the AUC on C to 0.894 but still predicts advance for 67\% of the stalls, so learning the target's image motion is not enough; conditioning the tip on it lowers this share to 30\%.
The flow forecast, trained on this video too, lowers it as much (29\%), which supports observing first, but ranks stalls and onsets worse (\cref{tab:bootstrap}).
Other baselines predict advance for 32\% (pseudo-labels), 38\% (DANN) and 67--100\% of the stalls (RSSM: 98\%); SlipWM, against the version without the observation stage, lowers the Brier score (0.169 to 0.101) and the energy score (16.5 to 13.7\,mm); false alarms rise from 2\% to 8\%.

\paragraph{Video world model.}
On the 890 seconds of C with enough context for it (270 stalls, five rollouts each), the Cosmos3-Edge fine-tune of \cref{sec:g2}, trained on the same labeled episodes without the video of group A, ranks stalls better than SlipWM without target video (AUC 0.899 \vs 0.820; advance for 76\% \vs 86\% of the stalls) but below SlipWM (0.928, 29\%; \cref{tab:bootstrap}).
Without that history and given plans sampled from SlipWM, it follows them and renders realistic image motion during stalls (\cref{sec:suppl-video}).
Given the video and encoders of group A instead, this variant adapts too: AUC 0.913 (onset 0.885) and advance for 43\% of the stalls with 7\% false alarms.
SlipWM stays less optimistic (29\%, 8\% false alarms) and reaches 0.928 (onset 0.888) with 32 samples in 60\,ms (10\,s per video rollout).

\paragraph{Leave one set out.}
Holding out each set (\cref{tab:loso}), SlipWM beats its version without the observation stage on Phantom~2 sets~3--4 and in onset AUC on all three; slip augmentation raises its stall AUC on each, significantly on Phantom~2.

\subsection{What carries the transmission state?}
\label{sec:ablation}

\paragraph{Motion, not appearance.}
\Cref{tab:ablation} (and \cref{fig:history} in the supplement) decomposes the input.
Robot telemetry alone (encoders and commands) reaches an onset AUC of 0.68, no better than knowing the acquisition set; a single frame reaches 0.73 and ten seconds of appearance history 0.74, whereas optical flow reaches 0.85.
Adding appearance features to optical flow \emph{lowers} it (0.82) and makes the model more optimistic (0.38--0.41 \vs 0.24), presumably because appearance lets the model recognize the place in the phantom, a shortcut that does not transfer.

\paragraph{History length.}
With motion inputs, history beyond 3.2\,s does not help (onset AUC 0.855 \vs 0.843 with 30\,s), nor does a 4$\times$4 grid of flow cells ($+$0.008).

\section{Limitations}
\label{sec:limitations}

All data come from colon phantoms, which may not reproduce the looping of a mobile sigmoid colon in patients.
The encoders, video and tracker cannot separate roller slip, specific to the robot, from shaft buckling or tip contact, which matter clinically; an idler-wheel encoder would separate the first from the others.
The encoder-to-tip delay varies~\cite{kapuria2026openrc} and the tracker updates about every third frame, which one-second windows mitigate; teleoperated data only let us score the logged commands.
We study one robot, dataset and video world model, and only two acquisition sets are stall-rich, so the coverage-gap experiment has one direction.
We predict one second ahead and test no planning or closed-loop control.
Slip augmentation scales the flow uniformly, whereas in real stalls the tissue still moves.

\section{Conclusion}
\label{sec:conclusion}

For a flexible endoscope, a push is a request, not a displacement: on real robot data the tip stalls in a fifth of full-push seconds, and models trained where stalls are rare, including a fine-tuned video world model, predict progress where there is none.
A world model that infers the transmission state from motion and predicts the image motion first detects these stalls and learns a new acquisition set without a tracker: a virtual sensor and a step toward autonomous colonoscopy.
World models of flexible robots should be judged by what a command did, not what was commanded.

\section*{LLM Usage Statement}
We used Claude (Anthropic) through the Claude Code agent as a coding and writing assistant.
Under the authors' direction it wrote and ran parts of the training, evaluation and figure code, and edited the wording of all sections.
The authors designed the study and experiments, checked the code and results, and take full responsibility for the content.

{
    \small
    \bibliographystyle{ieeenat_fullname}
    \bibliography{main}

@inproceedings{kapuria2026openrc,
  title    = {{OpenRC}: An Open-Source Robotic Colonoscopy Framework for Multimodal Data Acquisition and Autonomy Research},
  author   = {Kapuria, Siddhartha and Javazm, Mohammad Rafiee and Ikoma, Naruhiko and Ivatury, Joga and Nasseri, Mohammad Ali and Navab, Nassir and Alambeigi, Farshid},
  booktitle= {Medical Image Computing and Computer Assisted Intervention -- MICCAI 2026},
  pages    = {285--295},
  year     = {2026}
}

@article{rafieejavazm2026feeder,
  title    = {Analytical Design and Development of a Modular and Intuitive Framework for Robotizing and Enhancing the Existing Colonoscopy Procedures},
  author   = {Javazm, Mohammad Rafiee and Kulkarni, Yash and Xue, Jiaqi and Ikoma, Naruhiko and Alambeigi, Farshid},
  journal  = {Journal of Medical Devices},
  volume   = {20},
  number   = {6},
  year     = {2026},
  pages    = {061003}
}

@article{openh2026,
  title    = {{Open-H-Embodiment}: A Large-Scale Dataset for Enabling Foundation Models in Medical Robotics},
  author   = {Open-H-Embodiment Consortium and Nigel Nelson and Juo-Tung Chen and Jesse Haworth and Xinhao Chen and Lukas Zbinden and Dianye Huang and Alaa Eldin Abdelaal and Alberto Arezzo and Ayberk Acar and others},
  journal  = {arXiv preprint arXiv:2604.21017},
  year     = {2026}
}

@article{nvidia2026cosmos3,
  title    = {{Cosmos 3}: Omnimodal World Models for Physical {AI}},
  author   = {NVIDIA and Aditi and Niket Agarwal and Arslan Ali and Jon Allen and Martin Antolini and Adeline Aubame and Alisson Azzolini and Junjie Bai and Maciej Bala and others},
  journal  = {arXiv preprint arXiv:2606.02800},
  year     = {2026}
}

@article{nvidia2025cosmos,
  title    = {{Cosmos} World Foundation Model Platform for Physical {AI}},
  author   = {NVIDIA and Niket Agarwal and Arslan Ali and Maciej Bala and Yogesh Balaji and Erik Barker and Tiffany Cai and Prithvijit Chattopadhyay and Yongxin Chen and Yin Cui and others},
  journal  = {arXiv preprint arXiv:2501.03575},
  year     = {2025}
}

@article{gamazo2026dreams,
  title    = {{NVIDIA Cosmos-H-Dreams}: Real-Time Generative Physics Simulation for Surgical Robotics},
  author   = {Javier Gamazo Tejero and Lukas Zbinden and Keyur Sheth and Raghavendra K M and Nadim Daher and Diego Granero Maraña and Filip Binkiewicz and Patrick Thornycroft and Mahdi Azizian and Sean D. Huver},
  journal  = {arXiv preprint arXiv:2608.24199},
  year     = {2026}
}

@article{he2025cosmoshsurgical,
  title    = {{Cosmos-H-Surgical}: Learning Surgical Robot Policies from Videos via World Modeling},
  author   = {Yufan He and Pengfei Guo and Mengya Xu and Zhaoshuo Li and Andriy Myronenko and Dillan Imans and Bingjie Liu and Dongren Yang and Mingxue Gu and Yongnan Ji and others},
  journal  = {arXiv preprint arXiv:2512.23162},
  year     = {2025}
}

@article{lin2026endowam,
  title    = {{EndoWAM}: A Grounded World-Action Model for Generalizable Endoscopic Navigation},
  author   = {Jinsong Lin and Zikang Pan and Wanhao Liu and Chi Kit Ng and Liangjing Shao and Zihang Yu and Ziyu Wang and Yin Wang and Jiaxi Wang and Jeremy Yuen-Chun Teoh and others},
  journal  = {arXiv preprint arXiv:2608.01221},
  year     = {2026}
}

@article{yang2026mirabench,
  title    = {{MiraBench}: Evaluating Action-Conditioned Reliability in Robotic World Models},
  author   = {Tianzhuo Yang and Zihan Shen and Zirui Mi and Zhaoyi Zhang and Jiayi Zhou and Jiaming Ji and Juntao Dai and Jiawei Chen and Boyuan Chen and Yaodong Yang},
  journal  = {arXiv preprint arXiv:2605.29360},
  year     = {2026}
}

@article{chen2026followactions,
  title    = {Do Robotic World Models Really Follow Actions? {Diagnosing} and Aligning Action-Conditioned Generation for Policy Learning},
  author   = {Sixiang Chen and Jiaming Liu and Jixian Wu and Yichen Guo and Tinghao Wang and QR Li and Siyuan Qian and Peterson Co and Hao Chen and Jiajun Cao and others},
  journal  = {arXiv preprint arXiv:2608.24885},
  year     = {2026}
}

@article{yang2026tdcrflow,
  title    = {History-Conditioned Flow Matching for Probabilistic Dynamics of Tendon-Driven Continuum Robots},
  author   = {Hang Yang and Tingcong Liu and Junjie Xiong and Fangju Yang and Ke Wu},
  journal  = {arXiv preprint arXiv:2609.25658},
  year     = {2026}
}

@article{li2025worldeval,
  title    = {{WorldEval}: World Model as Real-World Robot Policies Evaluator},
  author   = {Yaxuan Li and Yichen Zhu and Junjie Wen and Chaomin Shen and Yi Xu},
  journal  = {arXiv preprint arXiv:2505.19017},
  year     = {2025}
}

@inproceedings{li2026kvlr,
  title    = {From Articulated Kinematics to Routed Visual Control for Action-Conditioned Surgical Video Generation},
  author   = {Bohan Li and Shuojue Yang and Baorui Peng and Xianda Guo and Erli Zhang and Youqi Tao and Junfeng Duan and Daguang Xu and Qi Dou and Xin Jin and others},
  booktitle= {Advances in Neural Information Processing Systems},
  year     = {2026}
}

@inproceedings{rapuri2026saw,
  title    = {{SAW}: Toward a Surgical Action World Model via Controllable and Scalable Video Generation},
  author   = {Rapuri, Sampath and Seenivasan, Lalithkumar and Schneider, Dominik and Soberanis-Mukul, Roger and He, Yufan and Ding, Hao and Xu, Jiru and Yu, Chenhao and Jing, Chenyan and Guo, Pengfei and others},
  booktitle= {Medical Image Computing and Computer Assisted Intervention -- MICCAI 2026},
  pages    = {447--457},
  year     = {2026}
}

@article{bao2026surgicalwam,
  title    = {{Surgical WAM}: A World-Action Model for Data-Efficient Surgical Robot Learning},
  author   = {Wenrui Bao and Tianyun Jiang and Zhiben Chen and Ser-Nam Lim and Peter D. Peng and Yuzhang Shang},
  journal  = {arXiv preprint arXiv:2608.11204},
  year     = {2026}
}

@article{liu2026crossscope,
  title    = {{CrossScope}: A Role-Asymmetric World Model for Joint Dual-Scope Surgical Video Prediction},
  author   = {Wanhao Liu and Jinsong Lin and Rulin Zhou and Chi Kit Ng and Wenbin Pan and Zhiqing Tang and Dongyue Li and Liwei Luo and Yanshen Wu and Panshuo Li and others},
  journal  = {arXiv preprint arXiv:2608.03211},
  year     = {2026}
}

@article{fu2026colodiff,
  title    = {{ColoDiff}: Integrating Dynamic Consistency With Content Awareness for Colonoscopy Video Generation},
  author   = {Fu, Junhu and Liang, Shuyu and Li, Wutong and Ma, Chen and Huang, Peng and Wang, Kehao and Chen, Ke and Lin, Shengli and Zhou, Pinghong and Li, Zeju and others},
  journal  = {IEEE Transactions on Medical Imaging},
  volume   = {45},
  number   = {7},
  pages    = {3505--3516},
  year     = {2026}
}

@inproceedings{fu2026depthpilot,
  title    = {{DepthPilot}: From Controllability to Reliability in Colonoscopy Video Generation},
  author   = {Fu, Junhu and Chen, Ke and Guo, Weidong and Liang, Shuyu and Xu, Jie and Ma, Chen and Wang, Kehao and Lin, Shengli and Li, Zeju and Wang, Yuanyuan and others},
  booktitle= {Medical Image Computing and Computer Assisted Intervention -- MICCAI 2026},
  pages    = {186--196},
  year     = {2026}
}

@article{huang2026survey,
  title    = {Surgical Video Generation From Diffusion to World Models: A Survey},
  author   = {Fuxiang Huang and Chenxu Zhang and Liang Han and Lei Zhang},
  journal  = {arXiv preprint arXiv:2608.26214},
  year     = {2026}
}

@inproceedings{bar2025nwm,
  title    = {Navigation World Models},
  author   = {Bar, Amir and Zhou, Gaoyue and Tran, Danny and Darrell, Trevor and LeCun, Yann},
  booktitle= {2025 IEEE/CVF Conference on Computer Vision and Pattern Recognition (CVPR)},
  pages    = {15791--15801},
  year     = {2025}
}

@article{bobrow2022c3vd,
  title    = {Colonoscopy {3D} video dataset with paired depth from {2D-3D} registration},
  author   = {Bobrow, Taylor L. and Golhar, Mayank and Vijayan, Rohan and Akshintala, Venkata S. and Garcia, Juan R. and Durr, Nicholas J.},
  journal  = {Medical Image Analysis},
  volume   = {90},
  pages    = {102956},
  year     = {2023}
}

@article{golhar2025c3vdv2,
  title    = {{C3VDv2} -- Colonoscopy {3D} video dataset with enhanced realism},
  author   = {Golhar, Mayank V. and Galeano Fretes, Lucas Sebastian and Ayers, Loren and Akshintala, Venkata S. and Bobrow, Taylor L. and Durr, Nicholas J.},
  journal  = {Scientific Data},
  volume   = {13},
  number   = {1},
  year     = {2026},
  pages    = {1273}
}

@article{luk2026defcol,
  title    = {{C3VD-DEFCOL}: A Deformable Colonoscopy Dataset with Time-Resolved {3D} Ground Truth and Realistic Appearance},
  author   = {Ethan Luk and Mayank V. Golhar and Anthony Song and Raúl Iranzo and Víctor M. Batlle and Lalithkumar Seenivasan and José M. M. Montiel and Nicholas J. Durr},
  journal  = {arXiv preprint arXiv:2606.07891},
  year     = {2026}
}

@inproceedings{ha2018worldmodels,
  title    = {Recurrent World Models Facilitate Policy Evolution},
  author   = {Ha, David and Schmidhuber, J\"{u}rgen},
  booktitle= {Advances in Neural Information Processing Systems},
  volume   = {31},
  year     = {2018}
}

@article{hafner2023dreamerv3,
  title    = {Mastering diverse control tasks through world models},
  author   = {Hafner, Danijar and Pasukonis, Jurgis and Ba, Jimmy and Lillicrap, Timothy},
  journal  = {Nature},
  volume   = {640},
  number   = {8059},
  pages    = {647--653},
  year     = {2025}
}

@inproceedings{alonso2024diamond,
  title    = {Diffusion for World Modeling: Visual Details Matter in {Atari}},
  author   = {Alonso, Eloi and Jelley, Adam and Micheli, Vincent and Kanervisto, Anssi and Storkey, Amos and Pearce, Tim and Fleuret, Fran\c{c}ois},
  booktitle= {Advances in Neural Information Processing Systems},
  volume   = {37},
  pages    = {58757--58791},
  year     = {2024}
}

@inproceedings{bruce2024genie,
  title    = {{Genie}: Generative Interactive Environments},
  author   = {Bruce, Jake and Dennis, Michael D and Edwards, Ashley and Parker-Holder, Jack and Shi, Yuge and Hughes, Edward and Lai, Matthew and Mavalankar, Aditi and Steigerwald, Richie and Apps, Chris and others},
  booktitle= {Proceedings of the 41st International Conference on Machine Learning},
  volume   = {235},
  pages    = {4603--4623},
  year     = {2024}
}

@inproceedings{yang2024unisim,
  title    = {Learning Interactive Real-World Simulators},
  author   = {Sherry Yang and Yilun Du and Seyed Kamyar Seyed Ghasemipour and Jonathan Tompson and Leslie Pack Kaelbling and Dale Schuurmans and Pieter Abbeel},
  booktitle= {The Twelfth International Conference on Learning Representations},
  year     = {2024}
}

@article{hu2023gaia1,
  title    = {{GAIA-1}: A Generative World Model for Autonomous Driving},
  author   = {Anthony Hu and Lloyd Russell and Hudson Yeo and Zak Murez and George Fedoseev and Alex Kendall and Jamie Shotton and Gianluca Corrado},
  journal  = {arXiv preprint arXiv:2309.17080},
  year     = {2023}
}

@inproceedings{finn2016unsupervised,
  title    = {Unsupervised Learning for Physical Interaction through Video Prediction},
  author   = {Finn, Chelsea and Goodfellow, Ian and Levine, Sergey},
  booktitle= {Advances in Neural Information Processing Systems},
  volume   = {29},
  year     = {2016}
}

@article{assran2025vjepa2,
  title    = {{V-JEPA 2}: Self-Supervised Video Models Enable Understanding, Prediction and Planning},
  author   = {Mido Assran and Adrien Bardes and David Fan and Quentin Garrido and Russell Howes and Mojtaba Komeili and Matthew Muckley and Ammar Rizvi and Claire Roberts and others},
  journal  = {arXiv preprint arXiv:2506.09985},
  year     = {2025}
}

@inproceedings{karras2022edm,
  title    = {Elucidating the Design Space of Diffusion-Based Generative Models},
  author   = {Karras, Tero and Aittala, Miika and Aila, Timo and Laine, Samuli},
  booktitle= {Advances in Neural Information Processing Systems},
  volume   = {35},
  pages    = {26565--26577},
  year     = {2022}
}

@inproceedings{ho2020ddpm,
  title    = {Denoising Diffusion Probabilistic Models},
  author   = {Ho, Jonathan and Jain, Ajay and Abbeel, Pieter},
  booktitle= {Advances in Neural Information Processing Systems},
  volume   = {33},
  pages    = {6840--6851},
  year     = {2020}
}

@article{chi2023diffusionpolicy,
  title    = {Diffusion policy: Visuomotor policy learning via action diffusion},
  author   = {Chi, Cheng and Xu, Zhenjia and Feng, Siyuan and Cousineau, Eric and Du, Yilun and Burchfiel, Benjamin and Tedrake, Russ and Song, Shuran},
  journal  = {The International Journal of Robotics Research},
  volume   = {44},
  number   = {10-11},
  pages    = {1684--1704},
  year     = {2025}
}

@article{oquab2024dinov2,
  title    = {{DINOv2}: Learning Robust Visual Features without Supervision},
  author   = {Maxime Oquab and Timoth{\'e}e Darcet and Th{\'e}o Moutakanni and Huy V. Vo and Marc Szafraniec and Vasil Khalidov and Pierre Fernandez and Daniel Haziza and Francisco Massa and Alaaeldin El-Nouby and others},
  journal  = {Transactions on Machine Learning Research},
  year     = {2024}
}

@inproceedings{kumar2021rma,
  title    = {{RMA}: Rapid Motor Adaptation for Legged Robots},
  author   = {Ashish Kumar and Zipeng Fu and Deepak Pathak and Jitendra Malik},
  booktitle= {Robotics: Science and Systems},
  year     = {2021}
}

@inproceedings{cho2014gru,
  title    = {Learning Phrase Representations using {RNN} Encoder--Decoder for Statistical Machine Translation},
  author   = {Cho, Kyunghyun and van Merrienboer, Bart and Gulcehre, Caglar and Bahdanau, Dzmitry and Bougares, Fethi and Schwenk, Holger and Bengio, Yoshua},
  booktitle= {Proceedings of the 2014 Conference on Empirical Methods in Natural Language Processing (EMNLP)},
  pages    = {1724--1734},
  year     = {2014}
}

@inproceedings{farneback2003flow,
  title    = {Two-Frame Motion Estimation Based on Polynomial Expansion},
  author   = {Farnebäck, Gunnar},
  booktitle= {Scandinavian Conference on Image Analysis (SCIA)},
  pages    = {363--370},
  year     = {2003}
}

@article{gneiting2007scoring,
  title    = {Strictly Proper Scoring Rules, Prediction, and Estimation},
  author   = {Gneiting, Tilmann and Raftery, Adrian E},
  journal  = {Journal of the American Statistical Association},
  volume   = {102},
  number   = {477},
  pages    = {359--378},
  year     = {2007}
}

@article{brier1950verification,
  title    = {Verification of forecasts expressed in terms of probability},
  author   = {Brier, Glenn W.},
  journal  = {Monthly Weather Review},
  volume   = {78},
  number   = {1},
  pages    = {1--3},
  year     = {1950}
}

@article{burgnerkahrs2015continuum,
  title    = {Continuum Robots for Medical Applications: A Survey},
  author   = {Burgner-Kahrs, Jessica and Rucker, D. Caleb and Choset, Howie},
  journal  = {IEEE Transactions on Robotics},
  volume   = {31},
  number   = {6},
  pages    = {1261--1280},
  year     = {2015}
}

@article{shah2000magnetic,
  title    = {Magnetic imaging of colonoscopy: An audit of looping, accuracy and ancillary maneuvers},
  author   = {Shah, Syed G. and Saunders, Brian P. and Brooker, Jim C. and Williams, Christopher B.},
  journal  = {Gastrointestinal Endoscopy},
  volume   = {52},
  number   = {1},
  pages    = {1--8},
  year     = {2000}
}

@article{bruce2018bending,
  title    = {Detection of endoscopic looping during colonoscopy procedure by using embedded bending sensors},
  author   = {Bruce, Michael and Choi, JungHun},
  journal  = {Medical Devices: Evidence and Research},
  volume   = {11},
  pages    = {171--191},
  year     = {2018}
}

@inproceedings{pitis2022mocoda,
  title    = {{MoCoDA}: Model-based Counterfactual Data Augmentation},
  author   = {Pitis, Silviu and Creager, Elliot and Mandlekar, Ajay and Garg, Animesh},
  booktitle= {Advances in Neural Information Processing Systems},
  volume   = {35},
  pages    = {18143--18156},
  year     = {2022}
}

@inproceedings{benaim2020speednet,
  title    = {{SpeedNet}: Learning the Speediness in Videos},
  author   = {Benaim, Sagie and Ephrat, Ariel and Lang, Oran and Mosseri, Inbar and Freeman, William T. and Rubinstein, Michael and Irani, Michal and Dekel, Tali},
  booktitle= {2020 IEEE/CVF Conference on Computer Vision and Pattern Recognition (CVPR)},
  pages    = {9919--9928},
  year     = {2020}
}

@inproceedings{pitis2020coda,
  title    = {Counterfactual Data Augmentation using Locally Factored Dynamics},
  author   = {Pitis, Silviu and Creager, Elliot and Garg, Animesh},
  booktitle= {Advances in Neural Information Processing Systems},
  volume   = {33},
  pages    = {3976--3990},
  year     = {2020}
}

@inproceedings{peng2018dynamics,
  title    = {Sim-to-Real Transfer of Robotic Control with Dynamics Randomization},
  author   = {Peng, Xue Bin and Andrychowicz, Marcin and Zaremba, Wojciech and Abbeel, Pieter},
  booktitle= {2018 IEEE International Conference on Robotics and Automation (ICRA)},
  pages    = {3803--3810},
  year     = {2018}
}

@inproceedings{tobin2017domain,
  title    = {Domain randomization for transferring deep neural networks from simulation to the real world},
  author   = {Tobin, Josh and Fong, Rachel and Ray, Alex and Schneider, Jonas and Zaremba, Wojciech and Abbeel, Pieter},
  booktitle= {2017 IEEE/RSJ International Conference on Intelligent Robots and Systems (IROS)},
  pages    = {23--30},
  year     = {2017}
}

@article{ganin2016dann,
  title    = {Domain-Adversarial Training of Neural Networks},
  author   = {Yaroslav Ganin and Evgeniya Ustinova and Hana Ajakan and Pascal Germain and Hugo Larochelle and Fran{\c{c}}ois Laviolette and Mario Marchand and Victor Lempitsky},
  journal  = {Journal of Machine Learning Research},
  volume   = {17},
  number   = {59},
  pages    = {1--35},
  year     = {2016}
}

@inproceedings{sun2020ttt,
  title    = {Test-Time Training with Self-Supervision for Generalization under Distribution Shifts},
  author   = {Sun, Yu and Wang, Xiaolong and Liu, Zhuang and Miller, John and Efros, Alexei and Hardt, Moritz},
  booktitle= {Proceedings of the 37th International Conference on Machine Learning},
  volume   = {119},
  pages    = {9229--9248},
  year     = {2020}
}

@inproceedings{wang2021tent,
  title    = {Tent: Fully Test-Time Adaptation by Entropy Minimization},
  author   = {Dequan Wang and Evan Shelhamer and Shaoteng Liu and Bruno Olshausen and Trevor Darrell},
  booktitle= {International Conference on Learning Representations},
  year     = {2021}
}

@inproceedings{hansen2021pad,
  title    = {Self-Supervised Policy Adaptation during Deployment},
  author   = {Nicklas Hansen and Rishabh Jangir and Yu Sun and Guillem Aleny{\`a} and Pieter Abbeel and Alexei A Efros and Lerrel Pinto and Xiaolong Wang},
  booktitle= {International Conference on Learning Representations},
  year     = {2021}
}

@inproceedings{seo2022apv,
  title    = {Reinforcement Learning with Action-Free Pre-Training from Videos},
  author   = {Seo, Younggyo and Lee, Kimin and James, Stephen L and Abbeel, Pieter},
  booktitle= {Proceedings of the 39th International Conference on Machine Learning},
  volume   = {162},
  pages    = {19561--19579},
  year     = {2022}
}

@inproceedings{baker2022vpt,
  title    = {Video {PreTraining} ({VPT}): Learning to Act by Watching Unlabeled Online Videos},
  author   = {Baker, Bowen and Akkaya, Ilge and Zhokov, Peter and Huizinga, Joost and Tang, Jie and Ecoffet, Adrien and Houghton, Brandon and Sampedro, Raul and Clune, Jeff},
  booktitle= {Advances in Neural Information Processing Systems},
  volume   = {35},
  pages    = {24639--24654},
  year     = {2022}
}

@inproceedings{schmidt2024lapo,
  title    = {Learning to Act without Actions},
  author   = {Dominik Schmidt and Minqi Jiang},
  booktitle= {The Twelfth International Conference on Learning Representations},
  year     = {2024}
}

@inproceedings{hafner2019planet,
  title    = {Learning Latent Dynamics for Planning from Pixels},
  author   = {Hafner, Danijar and Lillicrap, Timothy and Fischer, Ian and Villegas, Ruben and Ha, David and Lee, Honglak and Davidson, James},
  booktitle= {Proceedings of the 36th International Conference on Machine Learning},
  volume   = {97},
  pages    = {2555--2565},
  year     = {2019}
}

@misc{noonan2019buckling,
  title={Detecting endolumenal buckling of flexible instruments},
  author={Noonan, David P and Tanaka, Don A},
  year={2019},
  month=apr # "~2",
  publisher={Google Patents},
  note={US Patent 10,244,926}
}

@article{angelova2007slip,
  title    = {Learning and prediction of slip from visual information},
  author   = {Angelova, Anelia and Matthies, Larry and Helmick, Daniel and Perona, Pietro},
  journal  = {Journal of Field Robotics},
  volume   = {24},
  number   = {3},
  pages    = {205--231},
  year     = {2007}
}

@article{cho2019cecum,
  title    = {Identification of cecum time-location in a colonoscopy video by deep learning analysis of colonoscope movement},
  author   = {Cho, Minwoo and Kim, Jee Hyun and Hong, Kyoung Sup and Kim, Joo Sung and Kong, Hyoun-Joong and Kim, Sungwan},
  journal  = {PeerJ},
  volume   = {7},
  pages    = {e7256},
  year     = {2019}
}

@inproceedings{wen2024atm,
  title    = {Any-point Trajectory Modeling for Policy Learning},
  author   = {Chuan Wen and Xingyu Lin and John Ian Reyes So and Kai Chen and Qi Dou and Yang Gao and Pieter Abbeel},
  booktitle= {Robotics: Science and Systems},
  year     = {2024}
}

@inproceedings{xu2025im2flow2act,
  title    = {Flow as the Cross-domain Manipulation Interface},
  author   = {Xu, Mengda and Xu, Zhenjia and Xu, Yinghao and Chi, Cheng and Wetzstein, Gordon and Veloso, Manuela and Song, Shuran},
  booktitle= {Proceedings of The 8th Conference on Robot Learning},
  volume   = {270},
  pages    = {2475--2499},
  year     = {2025}
}

@inproceedings{collins2025amplify,
  title    = {{AMPLIFY}: Actionless Motion Priors for Robot Learning from Videos},
  author   = {Collins, Jeremy A. and Cheng, Loránd and Aneja, Kunal and Wilcox, Albert and Joffe, Benjamin and Garg, Animesh},
  booktitle= {2026 IEEE International Conference on Robotics and Automation (ICRA)},
  pages    = {6232--6239},
  year     = {2026}
}

@article{saerens2002adjusting,
  title    = {Adjusting the Outputs of a Classifier to New a Priori Probabilities: A Simple Procedure},
  author   = {Saerens, Marco and Latinne, Patrice and Decaestecker, Christine},
  journal  = {Neural Computation},
  volume   = {14},
  number   = {1},
  pages    = {21--41},
  year     = {2002}
}

@inproceedings{lipton2018bbse,
  title    = {Detecting and Correcting for Label Shift with Black Box Predictors},
  author   = {Lipton, Zachary and Wang, Yu-Xiang and Smola, Alexander},
  booktitle= {Proceedings of the 35th International Conference on Machine Learning},
  volume   = {80},
  pages    = {3122--3130},
  year     = {2018}
}

@inproceedings{ghifary2016drcn,
  title    = {Deep Reconstruction-Classification Networks for Unsupervised Domain Adaptation},
  author   = {Ghifary, Muhammad and Kleijn, W. Bastiaan and Zhang, Mengjie and Balduzzi, David and Li, Wen},
  booktitle= {Computer Vision -- ECCV 2016},
  pages    = {597--613},
  year     = {2016}
}

@article{sun2019udass,
  title    = {Unsupervised Domain Adaptation through Self-Supervision},
  author   = {Yu Sun and Eric Tzeng and Trevor Darrell and Alexei A. Efros},
  journal  = {arXiv preprint arXiv:1909.11825},
  year     = {2019}
}

@inproceedings{du2023unipi,
  title    = {Learning Universal Policies via Text-Guided Video Generation},
  author   = {Du, Yilun and Yang, Sherry and Dai, Bo and Dai, Hanjun and Nachum, Ofir and Tenenbaum, Josh and Schuurmans, Dale and Abbeel, Pieter},
  booktitle= {Advances in Neural Information Processing Systems},
  volume   = {36},
  pages    = {9156--9172},
  year     = {2023}
}

@inproceedings{lee2020cadm,
  title    = {Context-aware Dynamics Model for Generalization in Model-Based Reinforcement Learning},
  author   = {Lee, Kimin and Seo, Younggyo and Lee, Seunghyun and Lee, Honglak and Shin, Jinwoo},
  booktitle= {Proceedings of the 37th International Conference on Machine Learning},
  volume   = {119},
  pages    = {5757--5766},
  year     = {2020}
}

@inproceedings{nagabandi2019adapt,
  title    = {Learning to Adapt in Dynamic, Real-World Environments through Meta-Reinforcement Learning},
  author   = {Anusha Nagabandi and Ignasi Clavera and Simin Liu and Ronald S. Fearing and Pieter Abbeel and Sergey Levine and Chelsea Finn},
  booktitle= {International Conference on Learning Representations},
  year     = {2019}
}

@article{maimone2007vo,
  title    = {Two years of Visual Odometry on the {Mars} Exploration Rovers},
  author   = {Maimone, Mark and Cheng, Yang and Matthies, Larry},
  journal  = {Journal of Field Robotics},
  volume   = {24},
  number   = {3},
  pages    = {169--186},
  year     = {2007}
}

@inproceedings{yu2017preparing,
  title    = {Preparing for the Unknown: Learning a Universal Policy with Online System Identification},
  author   = {Wenhao Yu and Jie Tan and C. Karen Liu and Greg Turk},
  booktitle= {Robotics: Science and Systems},
  year     = {2017}
}

@article{do2014hysteresis,
  title    = {Hysteresis modeling and position control of tendon-sheath mechanism in flexible endoscopic systems},
  author   = {Do, T.N. and Tjahjowidodo, T. and Lau, M.W.S. and Yamamoto, T. and Phee, S.J.},
  journal  = {Mechatronics},
  volume   = {24},
  number   = {1},
  pages    = {12--22},
  year     = {2014}
}

@inproceedings{gu2022mid,
  title    = {Stochastic Trajectory Prediction via Motion Indeterminacy Diffusion},
  author   = {Gu, Tianpei and Chen, Guangyi and Li, Junlong and Lin, Chunze and Rao, Yongming and Zhou, Jie and Lu, Jiwen},
  booktitle= {2022 IEEE/CVF Conference on Computer Vision and Pattern Recognition (CVPR)},
  pages    = {17092--17101},
  year     = {2022}
}

@inproceedings{jiang2023motiondiffuser,
  title    = {{MotionDiffuser}: Controllable Multi-Agent Motion Prediction Using Diffusion},
  author   = {Jiang, Chiyu Max and Cornman, Andre and Park, Cheolho and Sapp, Benjamin and Zhou, Yin and Anguelov, Dragomir},
  booktitle= {2023 IEEE/CVF Conference on Computer Vision and Pattern Recognition (CVPR)},
  pages    = {9644--9653},
  year     = {2023}
}

@article{lee2020quadruped,
  title    = {Learning quadrupedal locomotion over challenging terrain},
  author   = {Lee, Joonho and Hwangbo, Jemin and Wellhausen, Lorenz and Koltun, Vladlen and Hutter, Marco},
  journal  = {Science Robotics},
  volume   = {5},
  number   = {47},
  year     = {2020},
  pages    = {eabc5986}
}
}

\clearpage
\onecolumn
\begin{center}
\Large\textbf{\thetitle}\\
\vspace{0.5em}Supplementary Material\\
\vspace{1.0em}
\end{center}
\appendix

\section{Implementation details}
\label{sec:suppl-impl}

\paragraph{Optical flow.}
Each video frame used by the model (every second frame, 15\,Hz) is converted to grayscale, padded to a square and resized to $128{\times}128$.
We compute Farneb\"ack flow~\cite{farneback2003flow} between consecutive 15\,Hz frames (pyramid scale 0.5, 3 levels, window 15, 3 iterations, polynomial neighborhood 5, $\sigma=1.2$) and rescale it to native pixels.
The five statistics per step are the median and mean flow magnitude, the mean horizontal and vertical flow, and the mean radial component $\langle f(x),\,x/\lVert x\rVert\rangle$ with $x$ measured from the image center, which is positive when the view expands.
The 4$\times$4 grid variant appends the mean horizontal flow, vertical flow and magnitude of each cell (48 values).

\paragraph{Inputs and normalization.}
Encoder changes are divided by their training standard deviation and clipped to $\pm5$; flow statistics are divided by their training standard deviation and clipped to $\pm10$.
History steps before the start of an episode are zero-padded and marked by the validity flag.
Targets are divided by the training standard deviation of the translation and rotation components.
Appearance features, used only in ablations, are the CLS token and the mean patch token of a frozen DINOv2-S~\cite{oquab2024dinov2} applied to the frame padded to a square and resized to $224{\times}224$ (768 values per step).

\paragraph{Architecture and optimization.}
The per-step MLP maps the inputs to 256 dimensions; the GRU has two layers of width 256.
Both denoisers are pre-norm transformers with four layers, width 256, four heads and a feed-forward width of 1024, a learned positional embedding, a 64-dimensional Fourier embedding of $c_\text{noise}$, and a zero-initialized output layer.
The observation denoiser predicts the five flow statistics of each future step, normalized like the input flow; the tip denoiser additionally embeds them in each token.
Both denoisers read the same $z_t$, so the observation loss also trains the history encoder.
EDM uses $\sigma_\text{data}=1$, $P_\text{mean}=-1.2$, $P_\text{std}=1.2$; sampling uses 18 Heun steps from $\sigma_\text{max}=20$ to $\sigma_\text{min}=0.002$ with $\rho=7$.
We train with AdamW (learning rate $3\cdot10^{-4}$, weight decay 0.01, 1k warm-up steps, cosine decay to 40k steps), batch size 512, gradient clipping at 1, and an EMA with decay 0.999, which we evaluate.
When adapting to a new acquisition set, each step adds a batch of 512 windows of its unlabeled episodes, with slip augmentation, to $\mathcal{L}_\text{obs}$ (\cref{eq:total}).
Training windows start at every 15\,Hz step with valid \EM over $[t-1\,\text{s},\,t+2\,\text{s}]$ (670{,}637 windows); evaluation uses the one-second grid of eligible windows with fixed sampling seeds.

\paragraph{World-model baselines.}
The latent world model follows DreamerV3~\cite{hafner2023dreamerv3}: a GRU state of width 512 and 32 categorical latents with 16 classes each (1\% uniform mixture, straight-through gradients).
The observation of a step is its five flow statistics, encoder change, validity flag and an encoder-availability flag, and its action the two commands of the step.
The posterior filters the 48 history steps and, during training, the 30 future steps with their recorded flow (encoder unavailable); MLP decoders (two layers of width 512, LayerNorm, SiLU) reconstruct the flow and encoder change of every step and read the tip motion of each future step, summed over the steps into the trajectory, from posterior states.
The KL terms use balancing (0.5 for the prior, 0.1 for the posterior) and free bits of one nat per step.
At test time the posterior filters the history and 32 rollouts of the prior under the future commands give the samples.
The regression applies an MLP (two hidden layers of width 1024) to $z_t$ and the future commands and predicts the normalized 2\,s trajectory with a squared loss.
Both have the optimizer, schedule and EMA of SlipWM, no slip augmentation, and 5.3M and 2.8M parameters.
In the coverage gap (\cref{tab:shift}), the latent world model adapted to group A adds, at each step, the reconstruction and KL terms of a batch of its unlabeled episodes (no tip term), as SlipWM adds $\mathcal{L}_\text{obs}^\text{new}$.
The flow forecast (\cref{tab:main,tab:shift}) and the pseudo-label baseline (\cref{tab:shift}) share a stall score of the next second's flow: a logistic regression on its five statistics averaged over the second, with the absolute horizontal and vertical flow, fit on the eligible training seconds (of the source sets in the coverage gap) and thresholded at its Youden point on them (the score, \vs the median flow magnitude, was selected on group B).
The pseudo-label baseline is the classifier of \cref{tab:main} with, at each step, a binary cross-entropy on a batch of unlabeled episodes of group A against the thresholded score of their recorded flow.
The flow forecast replaces the classifier's output by the five statistics, regressed with a squared loss on the training episodes (in the coverage gap, also on group A unless marked otherwise), and thresholds the score of the forecast; it gives no calibrated probability, so \cref{tab:main,tab:shift} report no Brier score for it. Trained only on eligible windows, the classifier reaches a test stall AUC of 0.863 and an onset AUC of 0.778, against 0.880 and 0.819 when trained on all windows.
The two-state Bayes filter is the classical model of a hidden transmission state: the state of a second is whether the tip moves less than 2\,mm in it, and the filter runs along each episode over consecutive seconds.
Its transition probabilities are counted on the training seconds, separately for seconds whose command is a pure full push and for all others, so that, like the world models, it knows the next command; its emission is the likelihood ratio of a logistic regression of the last second's state on the flow statistics of the flow logistic baseline, divided by the prior odds.
The stall score is the one-step prediction of the state of the next second.
On the test split it reaches a stall AUC of 0.864 and an onset AUC of 0.751, below the flow logistic baseline (0.873 and 0.786) and SlipWM (0.933 and 0.882); filtering the flow statistics over time adds nothing to them.

\paragraph{Cosmos3-Edge fine-tune.}
The video baseline starts from the public Cosmos3-Edge checkpoint~\cite{nvidia2026cosmos3}.
It conditions on 49 RGB frames (3.2\,s at 15\,Hz, padded to $416{\times}416$), 97 encoder and \EM tip-pose samples, 96 past commands and 128 future commands, and predicts 64 frames, 128 encoder samples and 128 tip poses.
We trained it with FSDP on eight L40S GPUs in BF16 for 20k updates (global batch 16; learning rate $10^{-5}$ for the generator and $5\cdot10^{-5}$ for new heads, cosine schedule), about 19\,h, on episodes of Phantom~1 set~1 and Phantom~2 sets~1--2.
For \cref{sec:g2}, we drew 150 stall and 150 advancing eligible validation seconds with a fixed seed from Phantom~2 sets~3--4, restricted to windows with 3.2\,s of history and 4.27\,s of future; we ran one rollout chunk per second (UniPC, 30 steps, seed 42) and read the tip pose predicted 30 frames after the current frame.
For \cref{sec:shift}, we ran five rollouts (seeds 42--46) on every eligible second of group C with the same history and future, and took the share of rollouts that move the tip less than 2\,mm as its stall probability; with the first rollout alone, its stall AUC is 0.872 and its optimism 65\%.
The variant without \EM history and with slip augmentation, like SlipWM, reaches a stall AUC of 0.886 on these seconds and predicts advance for 86\% of the stalls, the same as SlipWM without target video.
For the comparison of \cref{sec:g2}, we fine-tuned the model with \EM history on the 1{,}174 training episodes of the main split long enough for its window and scored it in the same way on the 1{,}598 eligible test seconds with that history and future.
The variants of \cref{sec:shift} use the episodes of the first fine-tune and the same recipe; these reruns use fewer GPUs with the same global batch and schedule.
The first removes the \EM tip history from the conditioning and predicts the tip pose in the frame of the current tip.
It applies slip augmentation to half of the pure-push windows, with $\eta\sim\mathcal{U}(0,0.6)$: video, tip history and future tip pose are read at the slowed time, while encoders and commands keep their values.
The second also receives 2\,s of the future as numeric tokens at 15\,Hz, the five flow statistics and the tip motion: the recorded future in training and, at test time, one sample per rollout of one SlipWM seed.
The third is the first with the video and encoders of the 560 episodes of group A long enough for its window (20{,}825 windows) added: each labeled window is joined by one window of group A, slipped likewise, that trains only the video and encoder outputs, the counterpart of $\mathcal{L}_\text{obs}^\text{new}$.
Image motion is the median Farneb\"ack flow magnitude of the decoded frames over the next second; it separates stalls from advance with an AUC of 0.833 for the first variant, 0.872 with the plans and 0.877 with group A (real video 0.927).

\paragraph{Latency.}
One prediction of SlipWM, 32 samples through both denoisers, takes 60\,ms on one L40S and 0.40\,s on CPU, and the optical flow of one frame pair 2.6\,ms on CPU.
One rollout of the Cosmos3-Edge fine-tune, including video decoding, takes about 10\,s on one L40S.

\FloatBarrier
\section{Data use}
\label{sec:suppl-data}

In the coverage-gap setting (\cref{sec:shift}), group A provides unlabeled training video, group B is used for validation, and group C is used for test evaluation (\cref{tab:shift}).
Group C consists of the test episodes of Phantom~2 sets~3--4, comprising 123 of the 279 test episodes in \cref{tab:main}; 59 of these 123 have eligible seconds.
\Cref{tab:bootstrap} also reports results separately for the remaining 156 test episodes from Phantom~1 set~1 and Phantom~2 sets~1--2.

\FloatBarrier
\section{Additional figures}
\label{sec:suppl-figs}

\begin{table}[h]
\centering
\caption{\textbf{Optimism under acquisition-set shift} on 300 validation seconds (150 stalls) from Phantom~2 sets~3--4, which the Cosmos3-Edge fine-tune (FT) never saw in training. Diffusion base: SlipWM without the observation stage and slip augmentation, with the stated input; mean over three seeds (std at most 0.022). $^\ddagger$Receives the \EM tip history. $\bar d_\text{stall}$: mean predicted 1\,s tip displacement on true stalls (truth: 1.0\,mm). Bold: best per column within each training set.}
\label{tab:g2}
\small
\setlength{\tabcolsep}{4pt}
\begin{tabular}{@{}lcccc@{}}
\toprule
 & \multicolumn{2}{c}{AUC$\uparrow$} & & \\
\cmidrule(lr){2-3}
Model & Stall & Onset & Optim.$\downarrow$ & $\bar d_\text{stall}$ (mm)\\
\midrule
\multicolumn{5}{@{}l}{\textit{Trained on the Cosmos3-Edge training episodes}}\\
Cosmos3-Edge FT$^\ddagger$ & \textbf{0.767} & \textbf{0.673} & \textbf{0.69} & \textbf{3.3} \\
Diffusion base, single frame & 0.491 & 0.483 & 1.00 & 9.7 \\
Diffusion base, motion history & 0.687 & 0.611 & 0.96 & 5.1 \\
\midrule
\multicolumn{5}{@{}l}{\textit{Trained on our split (all acquisition sets)}}\\
Diffusion base, single frame & 0.708 & 0.596 & 0.63 & 2.9 \\
Diffusion base, motion history & \textbf{0.887} & \textbf{0.809} & \textbf{0.24} & \textbf{1.6} \\
\bottomrule
\end{tabular}

\end{table}

\begin{figure}[!ht]
\centering
\includegraphics[width=.5\linewidth]{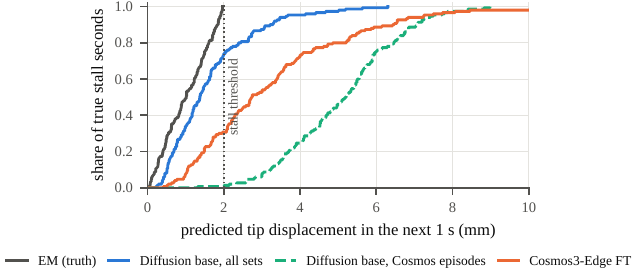}
\caption{\textbf{Predicted tip displacement on the 150 true stall seconds of \cref{tab:g2}.} Every true stall moves less than 2\,mm (gray). Trained on the Cosmos episodes, where stalls are rare, both the video model and the diffusion base predict advance for most stalls; trained on all acquisition sets, the diffusion base concentrates below the threshold. Its curves show the mean displacement of 32 samples, averaged over seeds.}
\label{fig:g2}
\end{figure}

\begin{figure}[!ht]
\centering
\includegraphics[width=.45\linewidth]{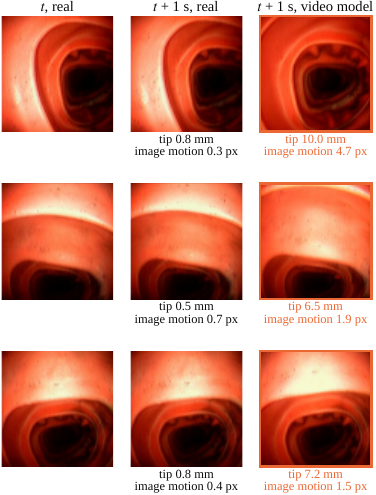}
\caption{\textbf{What the video model renders during a stall.} Three of the 150 true stalls of \cref{tab:g2}, chosen as those in which the tip moved less than 1\,mm and the Cosmos3-Edge fine-tune predicted the most tip travel (one per episode); they show the failure, not its typical size. Left and middle: real frames at $t$ and one second later. Right: the frame the video model generates for $t+1$\,s from the same history and commands (the rollout of \cref{tab:g2}). Below: \EM tip displacement and predicted tip displacement over the second, and the image motion of the real and generated video (median optical-flow magnitude per 15\,Hz step). The video model renders the progress it predicts.}
\label{fig:cosmos}
\end{figure}

\begin{figure}[!ht]
\centering
\includegraphics[width=.5\linewidth]{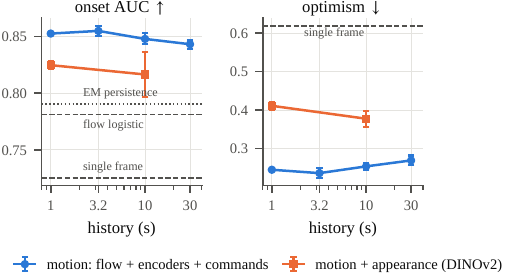}
\caption{\textbf{History length and appearance} (validation, mean${\pm}$std over three seeds). Motion alone is best at every history length, and histories beyond about 3\,s do not help. Dashed and dotted lines: baselines.}
\label{fig:history}
\end{figure}

\begin{figure}[!ht]
\centering
\includegraphics[width=.55\linewidth]{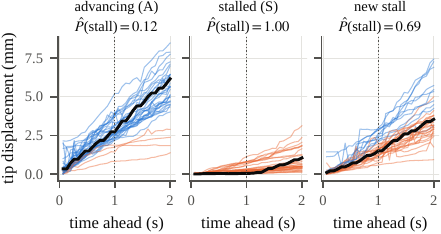}
\caption{\textbf{Sampled futures.} 32 trajectories (seed 0) for the advancing (A) and stalled (S) seconds of \cref{fig:episode} and for the first new stall in the same span; orange samples stall within 1\,s, blue samples advance, black is \EM. When the outcome is uncertain the samples split between the two modes instead of averaging them. The new stall is predicted ($\hat P=0.69$) although it lies close to the threshold (1.5\,mm in the labeled second after 2.2\,mm in the previous one).}
\label{fig:samples}
\end{figure}

\Cref{fig:samples} illustrates why we sample trajectories rather than regress them.
For a stalled second nearly all samples stay below the threshold; for an advancing second most samples advance but some stall, and the stall probability is read from this split.
The third example is a new stall close to the threshold: the tip moved 2.2\,mm in the previous second and 1.5\,mm in the labeled one, and 69\% of the samples stall.

\FloatBarrier
\section{Significance and further questions}
\label{sec:suppl-stats}

\Cref{tab:bootstrap} gives episode-level bootstrap intervals for the AUC differences discussed in \cref{sec:main,sec:shift}, and \cref{tab:queries} scores the stall questions of \cref{sec:main} that SlipWM answers from its samples without retraining.

\begin{table}[!ht]
\centering
\caption{\textbf{Episode-level bootstrap} (2{,}000 resamples of episodes with eligible seconds; episode counts below are those episodes) of AUC differences, with 95\% intervals. Learned models use their seed-averaged stall probability, so these differences need not equal those of the per-seed means in \cref{tab:main,tab:shift}. Oversampling: the version without the observation stage trained with the real stalls of the source sets oversampled to 20\% of the eligible windows instead of slip augmentation (\cref{sec:suppl-cross}).}
\label{tab:bootstrap}
\small
\begin{tabular}{@{}lcc@{}}
\toprule
AUC difference & Stall & Onset\\
\midrule
\multicolumn{3}{@{}l}{\textit{Test, all sets} (123 of 279 episodes, 335 stalls)}\\
\quad SlipWM $-$ SlipWM w/o obs. stage & +0.002 [-0.006, +0.011] & +0.004 [-0.018, +0.030] \\
\quad SlipWM $-$ SlipWM w/o slip aug. & +0.000 [-0.005, +0.008] & +0.002 [-0.011, +0.018] \\
\quad SlipWM $-$ classifier + aug. & +0.044 [+0.024, +0.075] & +0.059 [+0.024, +0.103] \\
\quad SlipWM $-$ classifier & +0.031 [+0.011, +0.050] & +0.028 [-0.009, +0.065] \\
\quad SlipWM $-$ single frame & +0.102 [+0.054, +0.146] & +0.088 [+0.031, +0.142] \\
\quad SlipWM $-$ flow forecast + flow logistic & +0.013 [+0.004, +0.025] & +0.021 [-0.003, +0.050] \\
\quad SlipWM $-$ latent world model (RSSM) & +0.020 [+0.008, +0.039] & +0.038 [+0.004, +0.080] \\
\quad SlipWM $-$ regression & +0.018 [+0.003, +0.042] & +0.026 [-0.004, +0.058] \\
\quad SlipWM $-$ flow logistic & +0.065 [+0.048, +0.085] & +0.105 [+0.063, +0.149] \\
\quad SlipWM $-$ EM persistence & +0.045 [+0.026, +0.068] & +0.094 [+0.050, +0.144] \\
\multicolumn{3}{@{}l}{\textit{Test, P1/set1 and P2/sets 1--2} (64 of 156 episodes, 41 stalls)}\\
\quad SlipWM $-$ SlipWM w/o obs. stage & -0.004 [-0.056, +0.035] & -0.006 [-0.083, +0.058] \\
\quad SlipWM $-$ SlipWM w/o slip aug. & -0.008 [-0.029, +0.013] & -0.014 [-0.049, +0.021] \\
\quad SlipWM $-$ classifier + aug. & +0.100 [-0.026, +0.236] & +0.055 [-0.052, +0.151] \\
\quad SlipWM $-$ classifier & +0.046 [-0.057, +0.133] & +0.039 [-0.066, +0.117] \\
\quad SlipWM $-$ single frame & +0.072 [-0.070, +0.210] & +0.076 [-0.073, +0.200] \\
\quad SlipWM $-$ flow forecast + flow logistic & +0.036 [+0.000, +0.073] & +0.043 [-0.045, +0.130] \\
\quad SlipWM $-$ latent world model (RSSM) & +0.070 [+0.005, +0.132] & +0.095 [-0.021, +0.225] \\
\quad SlipWM $-$ regression & +0.062 [-0.001, +0.129] & +0.057 [+0.002, +0.124] \\
\quad SlipWM $-$ flow logistic & +0.087 [+0.035, +0.144] & +0.107 [+0.009, +0.207] \\
\quad SlipWM $-$ EM persistence & +0.051 [-0.063, +0.141] & +0.108 [-0.021, +0.233] \\
\multicolumn{3}{@{}l}{\textit{Coverage gap, group C} (59 of 123 episodes, 294 stalls)}\\
\quad SlipWM $-$ SlipWM w/o target video & +0.098 [+0.058, +0.143] & +0.068 [+0.036, +0.109] \\
\quad SlipWM $-$ SlipWM w/o slip aug. & +0.003 [-0.004, +0.010] & +0.008 [-0.007, +0.027] \\
\quad SlipWM $-$ SlipWM w/o obs. stage & +0.066 [+0.035, +0.100] & +0.079 [+0.040, +0.114] \\
\quad SlipWM $-$ w/o obs. stage, + aux. flow loss & +0.025 [+0.007, +0.046] & +0.037 [+0.011, +0.064] \\
\quad SlipWM $-$ w/o obs. stage, + DANN & +0.032 [+0.017, +0.047] & +0.042 [+0.009, +0.075] \\
\quad SlipWM $-$ classifier + aug. & +0.122 [+0.081, +0.175] & +0.147 [+0.079, +0.226] \\
\quad SlipWM $-$ classifier & +0.138 [+0.096, +0.186] & +0.143 [+0.091, +0.197] \\
\quad SlipWM $-$ latent world model (RSSM) & +0.086 [+0.058, +0.120] & +0.153 [+0.102, +0.203] \\
\quad SlipWM $-$ latent world model (RSSM) w/o target video & +0.205 [+0.167, +0.253] & +0.237 [+0.176, +0.299] \\
\quad SlipWM $-$ regression w/o target video & +0.187 [+0.138, +0.250] & +0.181 [+0.120, +0.242] \\
\quad SlipWM $-$ classifier + flow pseudo-labels & +0.050 [+0.033, +0.067] & +0.075 [+0.043, +0.106] \\
\quad SlipWM $-$ flow forecast + flow logistic & +0.018 [+0.004, +0.035] & +0.032 [+0.003, +0.066] \\
\quad SlipWM $-$ flow forecast w/o target video & +0.088 [+0.050, +0.142] & +0.110 [+0.057, +0.170] \\
\quad SlipWM $-$ flow logistic & +0.061 [+0.039, +0.090] & +0.146 [+0.083, +0.211] \\
\multicolumn{3}{@{}l}{\textit{Group C, source sets only} (59 of 123 episodes, 294 stalls)}\\
\quad SlipWM w/o obs.\ stage $-$ w/o obs. stage and slip aug. & +0.076 [+0.041, +0.114] & +0.080 [+0.042, +0.121] \\
\quad SlipWM w/o obs.\ stage $-$ oversampling, no slip aug. & +0.078 [+0.053, +0.109] & +0.080 [+0.031, +0.128] \\
\multicolumn{3}{@{}l}{\textit{Group B, source sets only} (62 of 122 episodes, 616 stalls)}\\
\quad SlipWM w/o obs.\ stage $-$ w/o obs. stage and slip aug. & +0.080 [+0.055, +0.106] & +0.079 [+0.036, +0.117] \\
\quad SlipWM w/o obs.\ stage $-$ oversampling, no slip aug. & +0.143 [+0.107, +0.178] & +0.097 [+0.049, +0.144] \\
\multicolumn{3}{@{}l}{\textit{Group C, seconds scored for the Cosmos3-Edge FT} (54 of 123 episodes, 270 stalls)}\\
\quad SlipWM $-$ SlipWM w/o target video & +0.099 [+0.056, +0.152] & +0.069 [+0.037, +0.109] \\
\quad SlipWM $-$ Cosmos3-Edge FT & +0.038 [+0.015, +0.068] & +0.037 [-0.006, +0.083] \\
\quad SlipWM $-$ Cosmos3-Edge FT w/o EM & +0.049 [+0.026, +0.076] & +0.056 [+0.014, +0.104] \\
\quad SlipWM $-$ Cosmos3-Edge FT w/o EM, target video & +0.020 [+0.003, +0.038] & +0.014 [-0.009, +0.037] \\
\bottomrule
\end{tabular}

\end{table}

\begin{table}[!ht]
\centering
\caption{\textbf{Five-fold cross-validation} over the episodes of the main split, test predictions of the five folds pooled (774 episodes with eligible seconds, 2{,}713 stalls, one seed per fold), with episode-level bootstrap intervals as in \cref{tab:bootstrap}.}
\label{tab:kfold}
\small
\setlength{\tabcolsep}{3pt}
\begin{tabular}{@{}lcccc@{}}
\toprule
 & \multicolumn{2}{c}{AUC} & \multicolumn{2}{c}{SlipWM $-$ model}\\
\cmidrule(lr){2-3}\cmidrule(l){4-5}
Model & Stall & Onset & Stall & Onset\\
\midrule
\textbf{SlipWM (ours)} & 0.938 & 0.878 & -- & -- \\
Classifier & 0.881 & 0.798 & +0.057 [+0.050, +0.065] & +0.081 [+0.064, +0.098] \\
Regression & 0.915 & 0.842 & +0.023 [+0.017, +0.029] & +0.037 [+0.022, +0.050] \\
Flow forecast & 0.921 & 0.847 & +0.017 [+0.012, +0.021] & +0.031 [+0.017, +0.044] \\
Flow logistic & 0.888 & 0.797 & +0.050 [+0.043, +0.056] & +0.081 [+0.065, +0.097] \\
\bottomrule
\end{tabular}

\end{table}

\paragraph{Cross-validation.}
The test split has about 110 new stalls, too few to separate SlipWM from the strongest baselines on onsets.
We therefore split the episodes of each acquisition set of the main split into ten random groups and run five folds (two groups for test, one for validation, seven for training), so that every episode is tested once.
Each model is trained with one seed per fold and the configuration of \cref{tab:main}; the flow logistic baseline is fit on each fold's training episodes.
Pooled over the folds, SlipWM reaches a stall AUC of 0.938 and an onset AUC of 0.878, and every gap to the classifier, regression, flow forecast and flow logistic baseline is significant, in stall and in onset AUC (\cref{tab:kfold}); its onset AUC is the highest in each fold (0.868--0.896).
In the three stall-rare sets alone (155 stalls), its gaps to the flow forecast are within the noise.

\begin{table}[!ht]
\centering
\caption{\textbf{One model, several questions} (test split; 1{,}765 eligible seconds, 1{,}727 for the second second). SlipWM answers each question from the same 32 sampled trajectories (mean over seeds, std at most 0.003), the regression from its one trajectory, ranked by the predicted displacement in the second asked about (mean over seeds). The classifier (with slip augmentation, seed-averaged) and the flow logistic baseline only predict a stall of the first second at 2\,mm, which is used as their score for every question. Bold: best per question.}
\label{tab:queries}
\small
\begin{tabular}{@{}lrcccc@{}}
\toprule
Question & Stall & SlipWM & Regression & Classifier & Flow log.\\
\midrule
1st second, 1 mm & 9.6\% & \textbf{0.921} & 0.878 & 0.883 & 0.867 \\
1st second, 2 mm & 19.0\% & \textbf{0.933} & 0.911 & 0.895 & 0.873 \\
1st second, 3 mm & 26.6\% & \textbf{0.940} & 0.910 & 0.886 & 0.874 \\
1st second, 5 mm & 43.5\% & \textbf{0.923} & 0.890 & 0.839 & 0.857 \\
2nd second, 2 mm & 19.6\% & \textbf{0.891} & 0.878 & 0.813 & 0.836 \\
\bottomrule
\end{tabular}

\end{table}

\FloatBarrier
\section{Cross-set experiments: further results}
\label{sec:suppl-cross}

\begin{table}[!ht]
\centering
\caption{\textbf{How much target video.} SlipWM adapted with nested random subsets of the 571 unlabeled episodes of group A, drawn per acquisition set (Ep.: episodes); 0\%: SlipWM without target video. Mean over three seeds (std at most 0.022 for AUC and 0.03 for optimism).}
\label{tab:unlfrac}
\small
\setlength{\tabcolsep}{3pt}
\begin{tabular}{@{}lrcccccc@{}}
\toprule
 & & \multicolumn{3}{c}{Group B} & \multicolumn{3}{c}{Group C}\\
\cmidrule(lr){3-5}\cmidrule(l){6-8}
Video & Ep. & Stall & Onset & Optim. & Stall & Onset & Optim.\\
\midrule
0\% & 0 & 0.747 & 0.770 & 0.93 & 0.817 & 0.793 & 0.86 \\
10\% & 58 & 0.844 & 0.758 & 0.42 & 0.857 & 0.814 & 0.45 \\
30\% & 171 & 0.883 & 0.811 & 0.35 & 0.909 & 0.840 & 0.30 \\
100\% & 571 & 0.906 & 0.838 & 0.30 & 0.924 & 0.871 & 0.30 \\
\bottomrule
\end{tabular}

\end{table}

Oversampling real stalls is no substitute for slip augmentation: replacing advancing eligible windows of the source sets by real stalls so that stalls make up 20\% of the eligible windows of each batch (3.3\% without) lowers the optimism of SlipWM without the observation stage and slip augmentation on C from 96\% to 77\%, at 5.2\% false alarms, but leaves its stall AUC unchanged (0.753 \vs 0.761; on B 0.623 \vs 0.684), whereas slip augmentation raises it to 0.845 and 0.767 (\cref{tab:bootstrap}).

Adaptation does not need all of group A (\cref{tab:unlfrac}). With 30\% of its episodes (171), SlipWM predicts advance for as few stalls of group C as with all of them (30\%), at a stall AUC of 0.909 instead of 0.924; with 10\% (58), it already halves the optimism (86\% to 45\%) and raises the stall AUC from 0.817 to 0.857.

\begin{table}[!ht]
\centering
\caption{\textbf{Leave one acquisition set out.} Trained on our training episodes of the other four sets; SlipWM, its ablation without slip augmentation and the two adaptation baselines also use the held-out set's training episodes as unlabeled video. Scored on the held-out set's validation episodes (number of stall seconds in brackets); Phantom~2 sets~1--2 have too few stalls to be scored. Mean over three seeds. Bold: best stall and onset AUC per set among \EM-free models; optimism (Opt.) and false-alarm rate (FA) trade off and are not ranked. $^\dagger$Privileged, not ranked.}
\label{tab:loso}
\small
\footnotesize
\setlength{\tabcolsep}{3pt}
\begin{tabular}{@{}lcccccccccccc@{}}
\toprule
Held-out set & \multicolumn{4}{c}{P1/set1 (23)} & \multicolumn{4}{c}{P2/set3 (346)} & \multicolumn{4}{c}{P2/set4 (270)}\\
\cmidrule(lr){2-5}\cmidrule(lr){6-9}\cmidrule(lr){10-13}
Model & AUC & Onset & Opt. & FA & AUC & Onset & Opt. & FA & AUC & Onset & Opt. & FA\\
\midrule
Flow logistic & 0.680 & 0.673 & 0.70 & 0.141 & 0.846 & 0.746 & 0.49 & 0.076 & 0.893 & 0.749 & 0.65 & 0.014 \\
Classifier & 0.640 & 0.659 & 0.64 & 0.133 & 0.810 & 0.754 & 0.42 & 0.141 & 0.851 & 0.742 & 0.31 & 0.150 \\
Classifier + slip aug. & 0.623 & 0.627 & 0.74 & 0.143 & 0.801 & 0.747 & 0.37 & 0.163 & 0.848 & 0.747 & 0.28 & 0.149 \\
\midrule
w/o obs.\ stage and slip aug. & 0.709 & 0.711 & 0.65 & 0.083 & 0.875 & 0.819 & 0.28 & 0.133 & 0.901 & 0.801 & 0.18 & 0.161 \\
w/o obs.\ stage & 0.735 & 0.726 & 0.57 & 0.122 & 0.883 & 0.828 & 0.26 & 0.137 & 0.906 & 0.826 & 0.18 & 0.178 \\
w/o obs.\ stage, + aux.\ flow loss & 0.698 & 0.718 & 0.70 & 0.090 & 0.886 & 0.834 & 0.27 & 0.135 & 0.923 & 0.846 & 0.14 & 0.172 \\
w/o obs.\ stage, + DANN & \textbf{0.755} & 0.752 & 0.52 & 0.121 & 0.869 & 0.828 & 0.36 & 0.120 & 0.871 & 0.773 & 0.10 & 0.340 \\
w/o slip aug. & 0.652 & 0.694 & 0.71 & 0.064 & 0.877 & 0.829 & 0.26 & 0.152 & 0.919 & 0.837 & 0.16 & 0.159 \\
\textbf{SlipWM} & 0.730 & \textbf{0.757} & 0.68 & 0.090 & \textbf{0.894} & \textbf{0.858} & 0.24 & 0.138 & \textbf{0.932} & \textbf{0.858} & 0.14 & 0.151 \\
\midrule
\EM persistence$^\dagger$ & 0.719 & 0.736 & -- & -- & 0.856 & 0.752 & -- & -- & 0.901 & 0.753 & -- & -- \\
\bottomrule
\end{tabular}

\end{table}
\Cref{tab:loso} gives the full leave-one-set-out results summarized in \cref{sec:shift}, with the optimism and false-alarm rates of every model.
SlipWM beats its version without the observation stage on Phantom~2 sets~3 and~4 (0.894 \vs 0.883, 0.932 \vs 0.906), and in onset AUC on all three sets (by 0.03).
Slip augmentation raises the stall AUC of the adapted model on all three sets: 0.730 \vs 0.652 on Phantom~1, 0.894 \vs 0.877 and 0.932 \vs 0.919 on Phantom~2. An episode-level bootstrap as in \cref{tab:bootstrap} confirms the gain on Phantom~2 set~3 ($+$0.014, 95\% CI [$+$0.004, $+$0.029]) and set~4 ($+$0.009 [$+$0.000, $+$0.018]) but not on Phantom~1 ($+$0.089 [$-$0.019, $+$0.185], 23 stalls).
The reversal weight of DANN, 0.3, was selected on group B among 0.03, 0.1, 0.3 and 1.

\begin{table}[!ht]
\centering
\caption{\textbf{Prior-shift correction} of the models trained on the source sets only (\cref{tab:shift}, first block). Each stall probability is re-weighted from the source stall prior (3.4\% of the eligible training seconds) to a prior $\hat\pi_t$ estimated without labels on the eligible seconds of group A, by EM~\cite{saerens2002adjusting} or by black-box shift estimation (BBSE~\cite{lipton2018bbse}, soft predictions, class-conditional means on source validation); $\hat\pi_t$ is averaged over seeds. The stall AUC is unchanged. Mean over three seeds.}
\label{tab:labelshift}
\small
\begin{tabular}{@{}llcccc@{}}
\toprule
& & \multicolumn{2}{c}{Optimism} & \multicolumn{2}{c}{False alarm}\\
\cmidrule(lr){3-4}\cmidrule(l){5-6}
Model & Correction ($\hat\pi_t$) & B & C & B & C\\
\midrule
Flow logistic & none & 1.00 & 1.00 & 0.00 & 0.00 \\
 & EM (0.81) & 0.00 & 0.00 & 0.92 & 0.86 \\
 & BBSE (0.86) & 0.00 & 0.00 & 0.95 & 0.90 \\
\addlinespace
Classifier & none & 0.88 & 0.85 & 0.05 & 0.03 \\
 & EM (0.08) & 0.86 & 0.82 & 0.06 & 0.03 \\
 & BBSE (0.07) & 0.86 & 0.83 & 0.06 & 0.03 \\
\addlinespace
Classifier + slip aug. & none & 0.78 & 0.77 & 0.06 & 0.04 \\
 & EM (0.34) & 0.44 & 0.41 & 0.25 & 0.17 \\
 & BBSE (0.13) & 0.62 & 0.59 & 0.14 & 0.09 \\
\addlinespace
SlipWM w/o target video & none & 0.93 & 0.86 & 0.02 & 0.02 \\
 & EM (0.58) & 0.04 & 0.04 & 0.69 & 0.60 \\
 & BBSE (0.34) & 0.17 & 0.13 & 0.45 & 0.40 \\
\addlinespace
SlipWM (adapted, \cref{tab:shift}) & none & 0.30 & 0.30 & 0.09 & 0.08 \\
\bottomrule
\end{tabular}

\end{table}

The source-only models of \cref{tab:shift} could be optimistic only because stalls are rare in the source sets.
\Cref{tab:labelshift} corrects their probabilities for a change of the stall prior, estimated on the unlabeled video of group A that SlipWM adapts on.
No corrected model reaches the operating point of SlipWM on C (30\% optimism, 8\% false alarms): the classifier stays optimistic (82\%), and the others trade optimism for false alarms (classifier with slip augmentation, 41\% and 17\%; SlipWM without target video, 13\% and 40\%; flow logistic, 0\% and 86\%).
The estimated priors range from 0.07 to 0.86 across models, so the change between the sets is not a pure prior shift: the inputs given the label change as well.

\begin{table}[!ht]
\centering
\caption{\textbf{Sensitivity to slip augmentation} (group B, adapted with the video of group A, mean over three seeds). $\eta\sim\mathcal{U}(0,\eta_\text{max})$; $p$: share of the pure-push windows augmented.}
\label{tab:slipsens}
\small
\begin{tabular}{@{}lccccc@{}}
\toprule
Slip augmentation & Stall AUC & Onset AUC & Optimism & False alarm & ES (mm)\\
\midrule
No augmentation & 0.898 & 0.821 & 0.346 & 0.078 & 11.70 \\
$\eta_\text{max}=0.3$, $p=0.5$ & 0.901 & 0.824 & 0.293 & 0.100 & 11.63 \\
$\eta_\text{max}=0.6$, $p=0.5$ (ours) & 0.906 & 0.838 & 0.301 & 0.092 & 11.58 \\
$\eta_\text{max}=0.8$, $p=0.5$ & 0.905 & 0.833 & 0.281 & 0.097 & 11.61 \\
$\eta_\text{max}=0.6$, $p=0.25$ & 0.905 & 0.830 & 0.305 & 0.084 & 11.59 \\
$\eta_\text{max}=0.6$, $p=1$ & 0.899 & 0.826 & 0.175 & 0.211 & 11.74 \\
\bottomrule
\end{tabular}

\end{table}

\Cref{tab:slipsens} varies the two parameters of slip augmentation.
The stall AUC stays between 0.898 and 0.906 and the energy score within 0.2\,mm; augmenting all pure pushes ($p=1$) trades optimism for false alarms.

\FloatBarrier
\section{Generated video}
\label{sec:suppl-video}

\begin{table}[!ht]
\centering
\caption{\textbf{Quality of the generated frames} on the 890 seconds of group C (270 stalls; one rollout per second, within the endoscopic field of view), for the Cosmos3-Edge variants without \EM history and without group A, with and without SlipWM plans. Repeat: copying the current real frame. LPIPS with AlexNet; lower is better. Bold: best per row and horizon.}
\label{tab:video}
\small
\begin{tabular}{@{}lcccccc@{}}
\toprule
& \multicolumn{3}{c}{1\,s ahead} & \multicolumn{3}{c}{2\,s ahead}\\
Metric, seconds & Repeat & w/o plans & Plans & Repeat & w/o plans & Plans\\
\midrule
PSNR (dB), all & 20.77 & 21.69 & \textbf{22.89} & 18.32 & 19.10 & \textbf{20.23} \\
PSNR (dB), stalls & 25.44 & 23.14 & \textbf{26.21} & 22.32 & 20.25 & \textbf{23.56} \\
PSNR (dB), advancing & 18.75 & 21.05 & \textbf{21.45} & 16.58 & 18.60 & \textbf{18.78} \\
SSIM, all & 0.547 & 0.567 & \textbf{0.590} & 0.507 & 0.533 & \textbf{0.552} \\
SSIM, stalls & 0.624 & 0.600 & \textbf{0.661} & 0.568 & 0.555 & \textbf{0.613} \\
SSIM, advancing & 0.513 & 0.552 & \textbf{0.560} & 0.481 & 0.524 & \textbf{0.526} \\
LPIPS, all & 0.215 & 0.207 & \textbf{0.185} & 0.291 & 0.288 & \textbf{0.257} \\
LPIPS, stalls & \textbf{0.102} & 0.164 & 0.119 & \textbf{0.160} & 0.243 & 0.166 \\
LPIPS, advancing & 0.264 & 0.226 & \textbf{0.214} & 0.348 & 0.308 & \textbf{0.297} \\
\bottomrule
\end{tabular}

\end{table}

\begin{figure}[!ht]
\centering
\includegraphics[width=.45\linewidth]{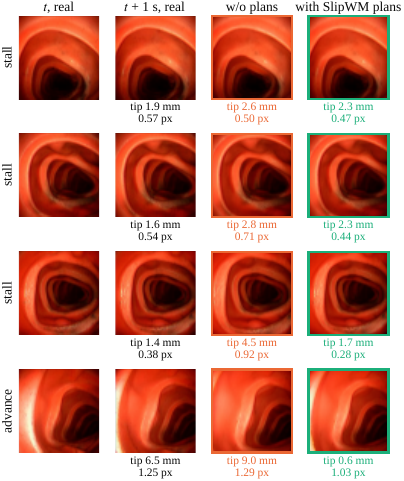}
\caption{\textbf{Video generated 1\,s ahead, without and with SlipWM plans}, on seconds of group C chosen by a fixed rule: the true stalls at the 25th, 50th and 75th percentile of the image motion rendered without plans (one per episode) and the median advancing second. Below each frame: tip displacement (\EM or predicted) and image motion per 15\,Hz step. In the advancing example the plan wrongly predicts a stall (0.6 \vs 6.5\,mm).}
\label{fig:videocompare}
\end{figure}

Given plans sampled from SlipWM, the Cosmos3-Edge variant without \EM history predicts advance for 31\% of the stalls of group C instead of 86\%, but because it follows the plans: the rank correlation of its predicted displacement with that of the plan is 0.997, and its AUC of 0.908 equals that of the five plans alone (0.907).
What it adds is the video: during stalls it renders 0.53\,px of image motion per step, against 0.87\,px without the plans and 0.54\,px in the real video; the variant trained with the video of group A also renders 0.53\,px.
\Cref{tab:video} compares the generated frames with the real ones, and \cref{fig:videocompare} shows examples.
With the plans, the frames are closer to the real ones in every row, most during stalls (1\,s ahead, PSNR $+$3.08\,dB, 95\% CI [$+$2.65, $+$3.37]; LPIPS $-$0.045 [$-$0.055, $-$0.038]; advancing seconds: $+$0.39\,dB [$+$0.13, $+$0.63]); 2\,s ahead, the difference on advancing seconds is within the noise.
During stalls the scene barely changes, so copying the current frame is a strong reference: the plans beat it in PSNR and SSIM but not in LPIPS.

\FloatBarrier
\section{Subsets and operating points}
\label{sec:suppl-subsets}

\begin{table}[!ht]
\centering
\caption{\textbf{Stall AUC on subsets of the test split}, by what happened in the previous second. ``Stall'' is the stall rate in the subset. Bold: best per subset. $^\dagger$Privileged, not ranked.}
\label{tab:subsets}
\small
\begin{tabular}{@{}lrrcccc@{}}
\toprule
Subset (test) & $n$ & Stall & SlipWM & Frame & Flow log. & EM$^\dagger$\\
\midrule
All eligible & 1765 & 19.0\% & \textbf{0.933} & 0.806 & 0.873 & 0.893 \\
Onset (prev.\ $\geq$2\,mm) & 1424 & 7.7\% & \textbf{0.882} & 0.776 & 0.786 & 0.797 \\
Strict onset (prev.\ $\geq$5\,mm) & 964 & 2.7\% & \textbf{0.820} & 0.785 & 0.788 & 0.703 \\
Continuing (stopped, pushing) & 310 & 70.6\% & \textbf{0.813} & 0.689 & 0.593 & 0.664 \\
After pause (stopped, not pushing) & 31 & 22.6\% & 0.876 & \textbf{0.879} & 0.702 & 0.708 \\
\bottomrule
\end{tabular}

\end{table}

\begin{figure}[!ht]
\centering
\includegraphics[width=.5\linewidth]{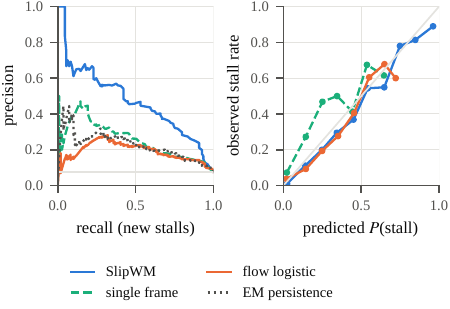}
\caption{\textbf{Test operating characteristics.} Left: precision--recall for new stalls (onset windows; gray: base rate). Right: reliability of $\hat P(\text{stall})$ on eligible windows (bins with at least 20 windows).}
\label{fig:operating}
\end{figure}

\Cref{tab:subsets} splits the test windows by the previous second.
Our model gains most where the tip is slowing down or already stopped.
On strict onsets, after at least 5\dmm of travel, the 26 stalls among 964 windows are too few to rank models: on the seed-averaged probabilities, SlipWM $-$ flow logistic is $+$0.040 [$-$0.071, $+$0.150].
After operator pauses the subset is too small (31 windows) for conclusions.

\begin{table}[!ht]
\centering
\caption{\textbf{Within one acquisition set} of the test split, where knowing the set carries no information: stall and onset AUC on the sets with at least 20 test stalls (stalls/new stalls in parentheses; Phantom~2 sets~1--2 have 1 and 11). Learned models: mean over three seeds. $^\dagger$Privileged, not ranked. Bold: best per column.}
\label{tab:withinset}
\small
\setlength{\tabcolsep}{3pt}
\begin{tabular}{@{}lcccccc@{}}
\toprule
& \multicolumn{2}{c}{P1/set1 (29/16)} & \multicolumn{2}{c}{P2/set3 (208/55)} & \multicolumn{2}{c}{P2/set4 (86/32)}\\
\cmidrule(lr){2-3}\cmidrule(lr){4-5}\cmidrule(lr){6-7}
Model & Stall & Onset & Stall & Onset & Stall & Onset\\
\midrule
Flow logistic & 0.738 & 0.660 & 0.884 & 0.755 & 0.854 & 0.765 \\
EM persistence$^\dagger$ & 0.776 & 0.703 & 0.899 & 0.770 & 0.867 & 0.756 \\
Classifier & 0.719 & 0.725 & 0.867 & 0.788 & 0.842 & 0.798 \\
Classifier + slip aug. & 0.634 & 0.680 & 0.865 & 0.763 & 0.833 & 0.787 \\
Flow forecast + flow logistic & 0.789 & 0.754 & 0.916 & 0.825 & 0.876 & 0.835 \\
Single frame (DINOv2) & 0.637 & 0.662 & 0.727 & 0.682 & 0.789 & 0.796 \\
Latent world model (RSSM) & 0.690 & 0.612 & 0.895 & 0.781 & 0.870 & 0.809 \\
Regression & 0.672 & 0.679 & 0.911 & 0.828 & 0.897 & 0.850 \\
SlipWM w/o obs.\ stage & 0.813 & 0.788 & 0.926 & 0.840 & 0.911 & \textbf{0.892} \\
SlipWM w/o slip aug. & \textbf{0.843} & \textbf{0.845} & 0.923 & 0.844 & \textbf{0.915} & \textbf{0.892} \\
\textbf{SlipWM (ours)} & 0.833 & 0.828 & \textbf{0.927} & \textbf{0.854} & 0.914 & 0.885 \\
\bottomrule
\end{tabular}

\end{table}

Within one acquisition set (\cref{tab:withinset}), SlipWM is ahead of every \EM-free baseline of \cref{tab:main} on Phantom~2 sets~3 and~4 and Phantom~1 set~1, in stall AUC (0.927, 0.914 and 0.833 \vs at most 0.916, 0.897 and 0.789) and in onset AUC (0.854, 0.885 and 0.828 \vs at most 0.828, 0.850 and 0.754).
Its latent encodes the transmission of the moment within a set: a linear probe of $z_t$ (ridge regression, five folds grouped by episode, mean over seeds) predicts the transmission ratio of the last second on the bench scale of \cref{sec:suppl-ratio} with $R^2$ of 0.85, 0.76 and 0.75 on these sets, against 0.78, 0.64 and 0.55 from the flow statistics, encoder changes and commands of that second, although the tracker that defines the ratio is never an input.
\Cref{fig:operating} shows the precision--recall curve for new stalls and the calibration of the predicted probabilities.

\FloatBarrier
\section{Normal insertion and the seconds before a stall}
\label{sec:suppl-normal}

\begin{table}[!ht]
\centering
\caption{\textbf{False alarms during normal insertion}: share of advancing full-push test seconds with $\hat P(\text{stall})\geq0.5$ (learned models: mean over three seeds). Steady advance: at least 5\,mm of tip travel in this and each of the two previous seconds.}
\label{tab:falsealarm}
\small
\begin{tabular}{@{}lrcccc@{}}
\toprule
Seconds & $n$ & SlipWM & Classifier & Classifier + aug. & Flow log.\\
\midrule
All advancing seconds & 1{,}430 & 6.2\% & 7.5\% & 7.1\% & 7.7\% \\
Sets with rare stalls & 761 & 1.7\% & 3.2\% & 3.3\% & 7.9\% \\
Steady advance & 623 & 0.3\% & 1.3\% & 1.3\% & 0.2\% \\
\bottomrule
\end{tabular}

\end{table}

Our data contain no insertion without a phantom, so we use two proxies for unobstructed insertion (\cref{tab:falsealarm}).
In the three acquisition sets in which stalls are rare (5.1\% of their pushes), SlipWM raises a false alarm in 1.7\% of the advancing seconds; during steady advance, in 0.3\%.
New stalls are preceded by a slowdown: in the three seconds before the 67 new stalls that follow three seconds of advance, the tip moved 5.0, 4.8 and 4.3\,mm per second, against 8.3, 8.0 and 8.0\,mm before the 1{,}048 advancing seconds with the same past, so transmission loss often develops over several seconds.
Stalls are standstills, not retractions: along the tip axis (the mean direction of advance on the training split), no full-push test second moves the tip backward by more than 0.3\,mm, and the median axial motion of a stalled second is $+$0.9\,mm.
The threshold lies well above the noise of the tracker: in 277 training seconds of 98 episodes in which the robot is idle (no command and no encoder change in that and the previous second), the \EM tip moves a median of 0.04\,mm in one second (95th percentile 0.49\,mm, 99th 1.04\,mm), and 0.4\% of these seconds reach 2\,mm; 54\% of the training stalls move less than 1\,mm.

\FloatBarrier
\section{Stalls defined by the transmission ratio}
\label{sec:suppl-ratio}

\begin{table}[!ht]
\centering
\caption{\textbf{Stalls defined by the transmission ratio} $\rho<\tau$: test AUC over the 1{,}746 full-push seconds in which the insertion encoder advanced (learned models: mean over three seeds). Stalls: share of positive seconds. SlipWM scores $P(\rho<\tau)$ from its samples; the other models score their 2\,mm stall probability.}
\label{tab:transmission}
\small
\setlength{\tabcolsep}{4pt}
\begin{tabular}{@{}lcccccc@{}}
\toprule
Scale $k$ & $\tau$ & Stalls & SlipWM & Classifier & Classifier + aug. & Flow log.\\
\midrule
Regression & 0.20 & 12\% & \textbf{0.934} & 0.864 & 0.854 & 0.881 \\
 & 0.35 & 21\% & \textbf{0.946} & 0.885 & 0.870 & 0.885 \\
 & 0.50 & 27\% & \textbf{0.947} & 0.883 & 0.866 & 0.886 \\
\midrule
Near-free & 0.20 & 23\% & \textbf{0.952} & 0.889 & 0.868 & 0.892 \\
 & 0.35 & 37\% & \textbf{0.926} & 0.848 & 0.827 & 0.873 \\
 & 0.50 & 51\% & \textbf{0.911} & 0.818 & 0.787 & 0.858 \\
\midrule
Bench test & 0.20 & 19\% & \textbf{0.939} & 0.880 & 0.863 & 0.880 \\
 & 0.35 & 30\% & \textbf{0.942} & 0.873 & 0.857 & 0.883 \\
 & 0.50 & 40\% & \textbf{0.921} & 0.842 & 0.817 & 0.872 \\
\bottomrule
\end{tabular}

\end{table}

A fixed 2\,mm threshold ignores how far the robot pushed.
We therefore also define a stall by the transmission ratio $\rho$: the tip displacement along the insertion axis in one second, divided by the displacement $k\,\Delta e$ expected from the advance $\Delta e$ of the insertion encoder (channel 3 of the robot state) in that second.
The encoder measures the motor, so $\rho$ includes roller slip.
A single factor does not hold across episodes, as speed, friction and slip vary, so we use three scales.
The first comes from a bench test of the robot's feeder~\cite{rafieejavazm2026feeder}, in which the unobstructed tip advanced 65\,mm for 441$^\circ$ of the insertion motor (4096 counts per revolution), 0.0130\,mm per count; free rolling of the 24.5\,mm drive wheel would give 0.0188.
The other two are estimated on the training split: by least-squares regression of the axial tip displacement on $\Delta e$ over full-push seconds (0.0079\,mm per count), and as the 90th percentile of the per-second ratio over advancing pushes, which approximates free transmission (0.017\,mm per count, between the bench and free-rolling values).
The encoder advance explains little of the tip motion: their correlation is 0.26, and the regression factor ranges from 0.005 to 0.014\,mm per count across acquisition sets.
\Cref{tab:perset} breaks the training split down by acquisition set.
In every set the insertion encoder turns about as fast in stalled as in advancing seconds.
In Phantom~2 sets~3--4, however, advancing seconds also move the tip about half as far per count as in the other sets (6.1--7.1 \vs 10.5--14.6$\times10^{-3}$\,mm per count, and 13.0 in the bench test), and stalls persist (0.74--0.83 \vs at most 0.20): transmission is reduced over these whole sessions, not only during stalls.
Nor is it the mix of tasks: in the same insertion task (keeping the lumen centered), 0.9--1.4\% of the eligible seconds stall in Phantom~2 sets~1--2 and 24--32\% in sets~3--4. Nor is it only a smaller gain: the one-second displacement in sets~3--4 is most often below 1\,mm (17\% of the eligible seconds in each set), whereas halving the displacements of sets~1--2 would put only 0.9--1.4\% of their seconds there. The data do not tell whether the rollers, the tube or the phantom setup changed between sessions, so we do not attribute these stalls to looping.
A 2\,mm stall corresponds to $\rho\approx0.39$ on the regression scale, 0.18 on the near-free scale and 0.24 on the bench scale (medians over test pushes).
SlipWM scores $P(\rho<\tau)$ from its samples, with the encoder advance of the previous second, known at prediction time, in the denominator.
It ranks best at every threshold and on all three scales (\cref{tab:transmission}).
Scoring the new event from the samples matters at large $\tau$: on the near-free scale at $\tau=0.5$, $P(\rho<0.5)$ reaches an AUC of 0.911, against 0.840 for SlipWM's own 2\,mm probability.

\begin{table}[!ht]
\centering
\caption{\textbf{Acquisition sets} (training split, eligible seconds). Persistence: stall rate of the seconds after a second in which the tip moved less than 2\,mm. Encoder counts/s: median advance of the insertion encoder. Advance: median tip displacement of advancing seconds. $k$: median axial tip displacement per encoder count over advancing seconds.}
\label{tab:perset}
\small
\setlength{\tabcolsep}{3pt}
\begin{tabular}{@{}lcccccccc@{}}
\toprule
& & & & & \multicolumn{2}{c}{Encoder counts/s} & Advance & $k$ \\
\cmidrule(lr){6-7}
Set & Episodes & Eligible s & Stalls & Persistence & advancing & stalled & (mm/s) & ($10^{-3}$\,mm/count)\\
\midrule
P1/set1 & 245 & 1,221 & 5.2\% & 0.20 & 643 & 608 & 7.6 & 10.5 \\
P2/set1 & 131 & 583 & 1.4\% & 0.02 & 633 & 645 & 10.0 & 14.6 \\
P2/set2 & 347 & 1,274 & 0.9\% & 0.15 & 670 & 634 & 9.8 & 13.5 \\
P2/set3 & 356 & 2,460 & 29.9\% & 0.74 & 654 & 649 & 5.3 & 7.1 \\
P2/set4 & 215 & 2,808 & 32.5\% & 0.83 & 664 & 693 & 4.8 & 6.1 \\
\bottomrule
\end{tabular}

\end{table}

\FloatBarrier
\section{Leakage control}
\label{sec:suppl-hold}

\begin{table}[!ht]
\centering
\caption{\textbf{Holding future commands.} Validation AUC with the logged commands and with all commands after the labeled second replaced by its last command.}
\label{tab:hold}
\small
\setlength{\tabcolsep}{5pt}
\begin{tabular}{@{}lcccc@{}}
\toprule
 & \multicolumn{2}{c}{Stall AUC} & \multicolumn{2}{c}{Onset AUC}\\
\cmidrule(lr){2-3}\cmidrule(l){4-5}
Model (validation, one seed) & logged & held & logged & held\\
\midrule
SlipWM & 0.921 & 0.921 & 0.861 & 0.859 \\
Appearance + motion, 10 s & 0.884 & 0.878 & 0.837 & 0.821 \\
Appearance + motion, 1 s & 0.894 & 0.890 & 0.822 & 0.812 \\
Motion, 10 s & 0.908 & 0.906 & 0.841 & 0.838 \\
Single frame & 0.795 & 0.796 & 0.721 & 0.725 \\
\bottomrule
\end{tabular}

\end{table}

The model receives the logged commands for the next two seconds.
If an operator reacted to a stall within the labeled second, later commands could reveal it.
\Cref{tab:hold} shows that holding the command after the labeled second changes the AUC by at most 0.016, and by at most 0.002 for SlipWM.

\paragraph{Response to the command.}
On validation, we resampled SlipWM (three seeds) from the same history and noise with altered future commands.
No outcome was recorded for the altered commands, so this checks the direction and size of the response, not closed-loop behavior.
Removing the command from 1{,}495 seconds of full push lowers the predicted 1\,s displacement from 3.65 to 1.37\,mm and raises the share of stalling samples from 0.36 to 0.76; adding a full push to 119 seconds without command raises the displacement from 1.03 to 3.11\,mm.
The logged commands explain the recorded motion better than the altered ones (lower energy score) in 89\% of the push seconds, 96\% of those without command and 92\% of 648 bending seconds whose bending we reversed.
The predicted gain from pushing is smaller on the seconds that really stall (0.98 \vs 2.89\,mm; it separates them with an AUC of 0.884).

\FloatBarrier
\section{Example episode}
\label{sec:suppl-teaser}

\begin{figure}[!ht]
\centering
\includegraphics[width=\linewidth]{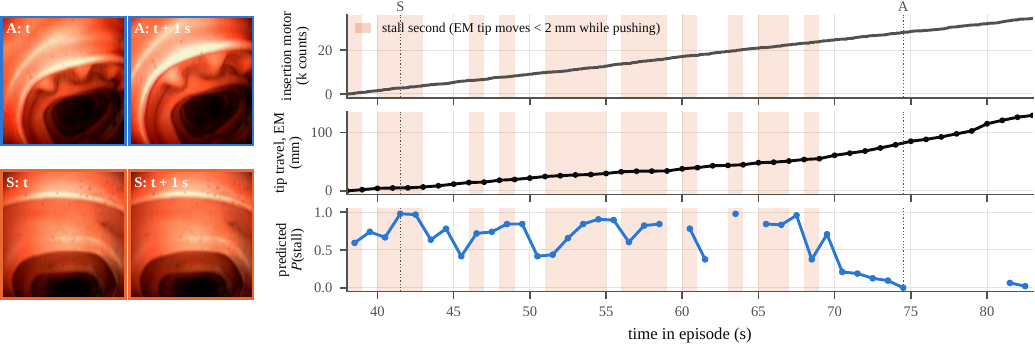}
\caption{\textbf{A held-out validation episode} in which the robot pushes the colonoscope at full insertion command.
The insertion motor turns at a constant rate (top), yet the \EM-tracked tip repeatedly stops (middle; shaded: seconds in which the tip moves less than 2\dmm while the robot pushes).
Frames 1\,s apart change when the tip advances (A, 6.1\,mm) and look almost identical when it stalls (S, 0.2\,mm).
From 3.2\,s of motion history, and without access to \EM, our model predicts for every second whether the next second will stall (bottom; gaps are seconds without a full push).}
\label{fig:episode}
\end{figure}

Among the 45\,s spans of validation episodes that contain a steady advance (at least 5\,mm of tip travel in a second and in each of the two previous seconds, as in \cref{sec:suppl-normal}), we chose the span whose eligible seconds are most balanced between stalls and advances (largest $\min(\#\text{stall},\#\text{advance})$).
\Cref{fig:teaser} uses its own examples: its stalled frames are the stall with the smallest displacement in the validation episode whose eligible seconds are most balanced, and its advancing frames a typical unobstructed advance: among eligible validation seconds of Phantom~2 in which the tip moves 9--12\,mm, the one whose two frames differ most.

\FloatBarrier
\section{Data, license and societal impact}
OpenRC~\cite{kapuria2026openrc} is released under CC BY 4.0 as part of Open-H-Embodiment~\cite{openh2026}.
It contains phantom experiments only and no patient data.
The main risk of this work is misplaced trust: SlipWM still misses part of the stalls (optimism of 0.27 on test, 0.30 after adapting to a new acquisition set) and has not been validated in patients, so its predictions should support, not replace, the operator's judgment, and a clinical use would require validation on patient data and a failure analysis of missed stalls.

\end{document}